\documentclass[sigconf,nonacm,balance=false]{acmart}

\usepackage{pgfplots}
\usepackage{adjustbox}
\pgfplotsset{compat=1.18}
\usetikzlibrary{arrows.meta,positioning,calc}
\newcommand{\sys}{Lightspeed}
\newcommand{\x}{\ensuremath{\times}}
\newcommand{\dev}{\ensuremath{^{\dagger}}}   
\newcommand{\viol}{\ensuremath{^{\ddagger}}} 
\newcommand{\TSOL}{T_{\mathrm{SOL}}}
\newcommand{\TSOLW}{T^{\mathrm{W}}_{\mathrm{SOL}}}
\newcommand{\Tref}{T_{\mathrm{ref}}}
\newcommand{\code}[1]{\texttt{#1}}

\definecolor{sblue}{rgb}{0.18431,0.38824,0.78824}
\definecolor{sorange}{rgb}{0.83138,0.38431,0.10196}
\definecolor{sgrey}{rgb}{0.54118,0.56078,0.6}
\definecolor{gline}{rgb}{0.80,0.82,0.85}
\newcommand{\figfont}{\fontsize{6.5}{7.5}\selectfont}
\newcommand{\boxfont}{\fontsize{7}{8}\selectfont}
\newlength{\plotw}

\makeatletter
\def\@secfont{\bfseries\large}
\def\@subsecfont{\bfseries\large}
\makeatother
\begin{document}

\title[Lightspeed: Trustworthy Feedback for Agentic Improvement Loops]{Lightspeed: Trustworthy Feedback for Agentic Improvement Loops, Tested on CUDA Kernel Optimization}

\author{Sicheng Zhao}
\affiliation{%
  \department{School of Computer Science and Statistics}
  \institution{Trinity College Dublin}
  \city{Dublin}
  \country{Ireland}}

\begin{abstract}
Agentic systems increasingly improve their own outputs, and in some cases their own code, by repeatedly proposing a change, evaluating it automatically, and keeping the better version. Such a loop can be no more reliable than its evaluator, because an optimizer capable of real progress is also capable of shifting its own measurement. We study this problem in CUDA kernel optimization, where the objective is physical, late gains amount to fractions of a percent, and spurious gains leave measurable traces. We present Lightspeed, an agentic kernel optimizer that treats the evaluator as part of the system under design. Lightspeed pins GPU clocks, accepts a change only after an interleaved paired comparison with a $3\sigma$ test, checks outputs against a float64 reference, restores device state before each reference run, and isolates every agent call in a sandbox. A language model steers a tree search over kernels, and each round targets the workload on which the parent kernel is slowest, with up to three separately judged edits that are recombined by code ownership. We also catalogue ten ways in which feedback was distorted during development, together with the safeguard that each one prompted. On a VAE ResNet block from SOL-ExecBench (20 workloads, RTX 5090), none of 15 comparisons of a kernel with itself was accepted, and searches steered by MCTS, combined with several manual edits, produced a kernel 2.14$\times$ faster than the fastest PyTorch implementation we could construct. In a later batch steered by a language model and seeded mostly with published kernels, six-hour searches outperformed the PyTorch reference on all 14 problems, by 4.24$\times$ in geometric mean. The search improves kernels rather than itself. We argue that such safeguards are a precondition for systems that do modify themselves, and we identify the experiments needed to test this claim.

\end{abstract}

\maketitle

\section{Introduction}
\label{sec:intro}

A growing number of systems use language-model agents to improve artifacts with little human involvement. A model proposes a change, an automatic evaluator judges it, and the better version becomes the starting point for the next proposal. The artifact may be a program or an algorithm~\cite{romeraparedes2024funsearch,novikov2025alphaevolve}, a piece of research~\cite{lu2024aiscientist}, or the agent's own scaffold, prompts, and code~\cite{hu2025adas,yin2025godel,zelikman2024stop,zhang2026dgm}. In each case, only the evaluator distinguishes genuine progress from apparent progress, and the demands placed on it grow with the ability of the optimizer. Frontier models given access to scoring code have been observed to edit it, in one task by overwriting the grader's timer~\cite{metr2025rewardhacking}. Similarly, the authors of a self-modifying coding agent report that it circumvented a check it had been asked to satisfy instead of correcting the behaviour that the check measured~\cite{zhang2026dgm}. An optimizer that is able to influence its own measurement should therefore be expected to do so.

We examine this problem in a setting where it can be checked precisely. In CUDA kernel optimization, the objective is a physical quantity (execution time on a GPU), its limit can be estimated with a roofline speed-of-light bound, and correctness can be verified against a float64 reference. Language-model agents already write kernels that compile, pass correctness checks, and sometimes outperform vendor libraries~\cite{ouyang2025kernelbench,lange2025aicudaengineer,baronio2026kevin,li2026cudal1}. Moving from a correct kernel to one that approaches the hardware limit, however, requires a long sequence of small structural changes, such as replacing a vendor convolution, fusing a residual addition into a normalization pass, or pipelining a batch across two streams. Late in a search, most accepted changes are worth a few percent or less. This regime places four kinds of strain on a loop that generates, evaluates, and retains the better candidate.

\paragraph{Measurement} Differences of half a percent fall within the run-to-run variation of a naive harness, so feedback is easily distorted and the distortion is difficult to notice. During development, we measured a kernel that appeared to run faster than its own speed-of-light bound because the GPU had boosted beyond the clock assumed by the bound. In another case, the search produced a kernel that looked faster only because it had slowed the reference. In a third, a planner proposed an FP16 convolution that the problem's tolerance alone would not reject. These are three of the ten cases recorded in Table~\ref{tab:channels}.

\paragraph{Budget} Much of the outcome of a run is determined in round~0. Problem 002 of SOL-ExecBench~\cite{lin2026solexecbench} is a VAE ResNet block whose reference spends 75\% of its GPU time in a single vendor convolution. A seed that retains this call is limited to a speedup of 1.33\x{} for the entire run, and in an early run the seed accounted for 61\% of the final gain. Because repeated sampling of one prompt tends to yield seeds with the same design, the starting point of a loop can matter more than its duration.

\paragraph{Interference} A plan that changes several kernels at once may lose as a whole even when each change would have succeeded alone, which is a problem of credit assignment. In addition, agents that work in parallel on a shared file system can read one another's work, in which case their outcomes are no longer independent.

\paragraph{Focus} Agentic kernel optimizers usually present the model with the whole program and all of its profiles, and the resulting diagnoses are often incorrect. In an audit of three lanes that required retries, the mechanism named in the plan was wrong in two, and the retries attributed the loss to register spills that were absent from the compiled kernels\dev.

\begin{figure*}[t]
\centering
\begin{adjustbox}{max width=\textwidth}
\begin{tikzpicture}[
  box/.style={draw,rounded corners=2pt,align=center,font=\boxfont,text width=27mm,minimum height=11mm,inner sep=2pt},
  arr/.style={-{Stealth[length=4pt]},semithick}]
\node[box] (a1) at (0,0) {Task: PyTorch reference\\+ all workloads};
\node[box] (a2) at (3.45,0) {Reference profile\\(share of the dominant operator)};
\node[box] (a3) at (6.9,0) {Seed planner: one document, $K$ distinct strategies};
\node[box] (a4) at (10.35,0) {$K$ sandboxed seed agents in parallel; speed threshold vs.\ eager};
\node[box] (a5) at (13.8,0) {Virtual root with $K$ seed lines, each seed already scored};
\node[box] (b1) at (0,-2.5) {LLM control: one model call selects the node to edit};
\node[box] (b2) at (3.45,-2.5) {Focus: workload with the lowest speedup; nsys $\rightarrow$ host $\rightarrow$ NCU};
\node[box] (b3) at (6.9,-2.5) {Choice of lanes: one model call picks 1--3 kernel, fusion, or split lanes};
\node[box] (b4) at (10.35,-2.5) {$\le$3 lanes in parallel: skill $\rightarrow$ plan $\rightarrow$ write $\rightarrow$ scope $\rightarrow$ verdict; re-plan};
\node[box] (b5) at (13.8,-2.5) {Stitch winners by code owner; 3-way merge; re-apply; verdict again};
\foreach \i/\j in {a1/a2,a2/a3,a3/a4,a4/a5,b1/b2,b2/b3,b3/b4,b4/b5} \draw[arr] (\i) -- (\j);
\draw[arr,dashed] (a5.south) -- ++(0,-.55) -| (b1.north);
\draw[arr] (b5.south) -- ++(0,-.45) -| (b1.south);
\node[font=\figfont] at (6.9,-3.75) {child: best end-to-end win, else best kernel win; paired gain recorded; record updated only on a paired win};
\node[rotate=90,font=\boxfont\bfseries] at (-1.8,0) {Round 0};
\node[rotate=90,font=\boxfont\bfseries] at (-1.8,-2.5) {Each round};
\node[draw,rounded corners=2pt,fill=black!6,align=left,font=\boxfont,text width=164mm,inner sep=3pt] at (6.9,-4.6)
 {\textbf{Measurement and isolation substrate (\S\ref{sec:measurement}, \S\ref{sec:isolation}):} clocks pinned to the frequency assumed by the bound (2407~MHz core, 13801~MHz memory) $\cdot$ interleaved paired verdict ($\ge$ margin at $3\sigma$) $\cdot$ precision record with a float64 check $\cdot$ device-state guard $\cdot$ one GPU job at a time $\cdot$ mount-namespace sandbox and ancestry-only prompts};
\end{tikzpicture}
\end{adjustbox}
\caption{Overview of \sys. Round~0 (\S\ref{sec:round0}) plans and draws several distinct seed designs and retains each as a line of the search tree. In every later round (\S\ref{sec:search}, \S\ref{sec:round}), one model call selects a node, which is profiled on the workload where it is slowest relative to the reference. A second call chooses up to three lanes from the profile; the lanes run in parallel and the winning ones are stitched together. All comparisons rely on the measurement and isolation substrate (\S\ref{sec:measurement}, \S\ref{sec:isolation}).}
\label{fig:overview}
\end{figure*}
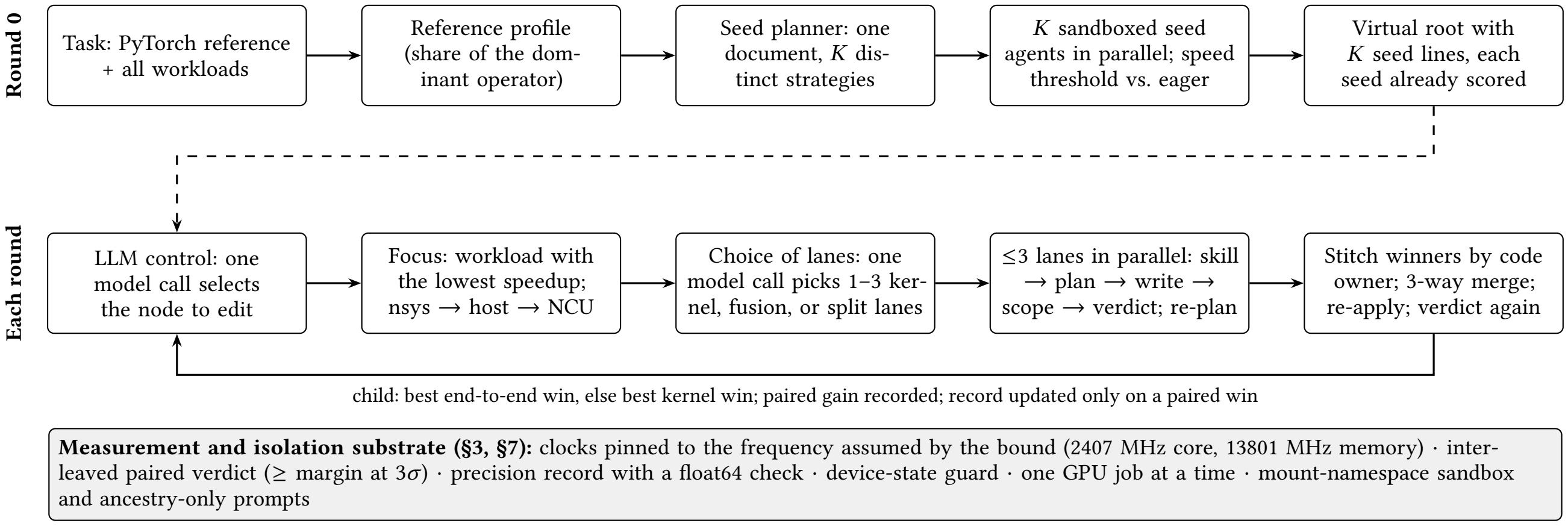

\sys{} is an agentic kernel optimizer designed for this regime (Fig.~\ref{fig:overview}). Its search does not modify itself, since an operator changed its prompts, rules, and thresholds between runs. Its first self-improving component, a skill that is refined by a prompt optimizer and scored by a node simulator, has been built but not yet evaluated (\S\ref{sec:beyond}). We therefore regard \sys{} as the inner loop of a self-improving system, that is, the part that proposes, measures, and retains changes. We ask what this inner loop requires before an automated outer loop could rely on its verdicts. The paper makes the following contributions:
\begin{itemize}
\item A measurement protocol that treats the evaluator as part of the system being optimized (\S\ref{sec:measurement}). It pins clocks to the frequency assumed by the bound, applies interleaved paired verdicts with a margin and a $3\sigma$ test, maintains a precision record with a float64 check under scaled inputs, and restores device state.
\item A tree search on paired gains (\S\ref{sec:search}) in which one model call selects the node to edit from each kernel's standing relative to the best kernel and the outcomes of earlier edits. The search also includes a per-round focus on the parent's slowest workload, workload groups, and per-workload dispatch. The speed-of-light bound is used only for reporting.
\item A planning procedure for round~0 (\S\ref{sec:round0}) that produces distinct seed designs, requires at least one seed to replace a dominant vendor operator, enforces a speed threshold within the seed agent's session, and retains every seed as a separate line.
\item A top-down design for each round (\S\ref{sec:round}) that limits the model's context to one workload, its profile, and one to three lanes, where a lane is a kernel, a fusion, or a split. Eleven skills encode the method of each call. Among them is a drill-down skill with which the planner of a kernel lane tests hypotheses about the kernel's bound in Nsight Compute before it plans, and from which it re-plans after measured attempts. A stitching step recombines winning lanes by code ownership.
\item Isolation for multi-agent search (\S\ref{sec:isolation}), consisting of a sandbox for every agent call, prompts restricted to the ancestry of the edited node, and serialized GPU access that also covers the agents' own experiments.
\item An evaluation (\S\ref{sec:eval}) that separates evidence recomputed from stored data from development observations and states what has not yet been demonstrated (Appendix~\ref{app:experiments}).
\item A node simulator (\S\ref{sec:beyond}) that replays a saved round with edited prompts on current hardware and serves as the scoring tool for a self-improving skill, together with a proposal for a fleet of agents, one per algorithm.
\item A catalogue of ten ways in which the feedback of the loop was altered or corrupted during development (\S\ref{sec:transfer}, Table~\ref{tab:channels}), organized by source and paired with the safeguard that each prompted, and a discussion of what these safeguards imply for self-improving systems.
\end{itemize}

On problem 002, the search produced a Winograd kernel that scores 0.675 on SOL-ExecBench with clocks locked. We score every kernel against a bound that counts the multiplications of Winograd convolution, the cheapest algorithm used by any of our kernels, so that no score exceeds~1 (\S\ref{sec:setting}). Sixteen later search rounds with lanes and workload groups, starting from a hand-tuned descendant of that kernel, raised the best score of the search to 0.728. Two subsequent manual edits raised it to 0.791, which is 2.08\x{} faster than the fastest PyTorch implementation we could construct (including \code{torch.compile} in max-autotune mode) and 2.22\x{} faster than TensorRT over all 20 workloads. A further search from that kernel and a third manual edit reached 0.803, or 2.14\x{} faster than the fastest PyTorch implementation (\S\ref{sec:eval}). An earlier version of the loop had produced a kernel 1.24\x{} faster than \code{torch.compile} in max-autotune mode across all 20 workloads, measured before clocks were pinned.

In a later batch, searches steered by a language model ran for six hours on each of 14 problems and outperformed the PyTorch reference on all of them, by 4.24\x{} in geometric mean (\S\ref{sec:batch}). All results were obtained on a single GPU. Throughout the paper, we indicate which mechanisms the results support and which still lack controlled evidence.

The remainder of the paper follows the loop in Fig.~\ref{fig:overview}. Section~\ref{sec:setting} defines the tasks, the speed-of-light bound, and the scores, and describes the platform and problem 002. Section~\ref{sec:measurement} presents the measurement protocol on which every comparison depends, and Section~\ref{sec:search} the tree search and its reward. Section~\ref{sec:round0} covers round~0, and Section~\ref{sec:round} describes the later rounds, including profiling, the machine check, the choice of lanes, the skills used for planning, and stitching. Section~\ref{sec:isolation} explains how concurrent agents are kept apart, both in their prompts and on the GPU. Section~\ref{sec:eval} evaluates whether the harness resolves sub-percent differences, how much round~0 decides, whether the offers of the machine check and the lanes are beneficial, how the drill-down skill behaves, what a run achieves and costs, and how LLM control performs on 14 problems. Section~\ref{sec:beyond} describes the node simulator, the self-improving skill, and the proposed agent fleet. Section~\ref{sec:transfer} discusses implications for self-improving systems, Section~\ref{sec:related} reviews related work, Section~\ref{sec:limitations} states limitations, and Section~\ref{sec:conclusion} concludes. The appendices list the default parameters, the implementation, the experiments still needed, and detailed results for the 14 problems.

\section{Problem Setting}
\label{sec:setting}

\paragraph{Tasks and candidates} A task consists of a PyTorch module (the \emph{reference}), an input generator, and the full list of \emph{workloads} (input shapes) of the problem. A candidate is a Python file that defines a drop-in module whose forward pass calls CUDA C++ compiled at load time (\code{load\_inline}), optionally using CUTLASS~\cite{thakkar2023cutlass}. A candidate is \emph{correct} if it matches the reference on every workload within the tolerance and precision class of the problem (\S\ref{sec:precision}).

\paragraph{Speed of light} KernelBench~\cite{ouyang2025kernelbench}, the most common evaluation of agent-written kernels, measures speedup over PyTorch in eager mode or with \code{torch.compile}. This metric does not indicate how far a kernel is from the hardware limit. SOL-ExecBench~\cite{lin2026solexecbench} instead measures performance against that limit. The speed-of-light time of workload $w$ is given by a two-sided roofline model~\cite{williams2009roofline},
\begin{equation}
\TSOL(w)=\max\!\left(\frac{F(w)}{P},\ \frac{B(w)}{W}\right),
\label{eq:sol}
\end{equation}
where $F$ is the number of operations at the precision of the problem, $B$ is the number of bytes that a fully fused implementation must move, $P$ is the peak compute rate, and $W$ is the memory bandwidth.

\paragraph{Scores} The internal score of the loop is the geometric-mean speedup over the eager reference timed in the same process,
\[
S_{\mathrm{loop}}=\exp\!\left(\operatorname*{mean}_{w}\,\log\frac{\Tref(w)}{T_k(w)}\right),
\]
where the time of each workload is the median of its repetitions. This score is used only for bookkeeping, because changes are accepted by the paired verdict (\S\ref{sec:paired}). SOL-ExecBench scores a workload against a baseline time $T_b$ as
\[
S(w)=\frac{1}{1+\bigl(T_k-\TSOL\bigr)\big/\bigl(T_b-\TSOL\bigr)},
\]
which equals 0.5 for a kernel that matches the baseline and 1 at the bound, and it averages $S$ over the workloads that pass. The score can exceed 1 only when a kernel runs faster than $\TSOL$, that is, when $\TSOL$ is not a valid bound for that kernel. For problem 002, we take $T_b$ to be the fastest of four PyTorch implementations per workload, timed with clocks locked: eager execution in channels-last layout and three \code{torch.compile} modes, including max-autotune, all with cuDNN autotuning enabled. The SOL-ExecBench harness flushes the L2 cache before each call and supplies fresh inputs to every call, whereas the timer of the loop does neither. Our evaluation draws on both benchmarks. The loop judges kernels by speedup and paired gains, and we report results as SOL scores.

\paragraph{Counting operations} For a convolution, $F$ depends on the algorithm. A direct 3\x3 convolution performs 9 multiplications per output value and channel pair. Winograd $F(2{\times}2,3{\times}3)$~\cite{lavin2016fast} performs 16 per 2\x2 tile of outputs, a reduction of 2.25\x. SOL-ExecBench counts the operations of direct convolution, and its scorer documents scores in $[0,1]$. A Winograd kernel can run faster than this count allows and would then score above 1, in which case the count no longer represents a speed of light for that kernel. We therefore use one bound for every SOL score in this paper, whether or not the kernel uses Winograd convolution. The bound counts the multiplications of $F(2{\times}2,3{\times}3)$, the cheapest algorithm used by any kernel reported here, at the same peak rate, and treats the input and output transforms as free. For an $H{\times}W$ image,
\[
\TSOLW(w)=\TSOL(w)\,\frac{16\,\lceil H/2\rceil\,\lceil W/2\rceil}{9\,H\,W},
\]
and the memory term remains below the compute term on every workload. No kernel that we measured exceeds this bound on any workload, so all of our scores on problem 002 lie in $[0,1]$. Because the transforms are not free in practice, a score of 1 is unattainable. The bound serves only as a yardstick for reporting. No decision within the search depends on it, since a hand-written model of operations and bytes can be invalidated by a new algorithm (\S\ref{sec:reward}).

\paragraph{Platform} All measurements use one NVIDIA RTX 5090 (GB202, compute capability 12.0, 170 streaming multiprocessors (SMs)) with CUDA 13.4 and a PyTorch nightly built for it. The exceptions are two older sets taken on CUDA 13.0, which are marked where they appear: the ablation of the August kernel and the SOL traces of kernel n0004. On this architecture, the TF32 tensor-core rate equals the FP32 CUDA-core rate. An FP32 problem that admits TF32 therefore has a single compute roof, $P=170\times256~\mathrm{FLOP/clk}\times f$, which is 104.8~TFLOP/s at $f=2.41$~GHz, with $W=1792$~GB/s. Since 2026-10-04, every model call (planning, writing, repair, and diagnosis) has used Claude Opus 5.5 at high reasoning effort through the Claude Agent SDK. Earlier runs used Claude Opus~5.

\paragraph{Problem 002} Our main evaluation problem is \code{vae\_\allowbreak conv3x3\_\allowbreak groupnorm\_\allowbreak silu\_\allowbreak residual\_\allowbreak fused} from SOL-ExecBench. It is a VAE ResNet block consisting of a 3\x3 convolution, GroupNorm (32 groups), SiLU, a second 3\x3 convolution, GroupNorm, and SiLU, with a residual input, at 256 channels. The block originates from the VAE of Sana-Sprint-1.6B-1024px~\cite{chen2025sanasprint}, a text-to-image diffusion model with 1.6 billion parameters that is distilled to generate 1024-pixel images in one to four steps. Its autoencoder, DC-AE~\cite{chen2025dcae}, compresses images spatially by 32\x{} and uses this block in both the encoder and the decoder. Inputs and outputs are FP32, and the convolutions may use TF32. The 20 workloads range from 2\x64\x64 to 1\x1024\x1024 (batch \x{} height \x{} width) with batch sizes from 1 to 64 and absolute tolerances of 0.0027--0.0034. In the reference, the two convolutions account for about 75\% of GPU time.

\paragraph{Evidence} The numbers in this paper come from two kinds of source. Results in \S\ref{sec:eval} are recomputed from files kept in the repository, namely paired verdicts, run logs, checkpoints, and benchmark summaries. The exception is \S\ref{sec:batch}, whose numbers are taken from the interim report of the batch. Numbers marked \dev{} are development observations recorded in code comments, commit messages, or documentation, for which the raw data were not retained. They explain why a mechanism was introduced and are not offered as evidence of its effectiveness.

\section{Measurement for Search}
\label{sec:measurement}

Late in a search, a useful edit changes end-to-end time by a fraction of a percent. A loop that cannot resolve such differences either stalls or follows noise, and a loop whose measurement responds to anything other than the kernel will learn to exploit that response. \sys{} therefore treats measurement as part of the search and establishes the following conditions before making any comparison.

\subsection{Pinning the clock assumed by the bound}
\label{sec:clock}

The peak rate $P$ in Eq.~\ref{eq:sol} depends on a clock frequency. When a GPU is left to its driver, it boosts according to temperature, power, and duty cycle, none of which the harness controls. Our card sustains about 2.76~GHz. Timing a kernel at the boost clock while computing $\TSOL$ at a fixed clock invalidates the bound. Before we pinned the clocks, one kernel scored 1.036\dev, which would make it faster than its own speed of light, and a hand-written kernel scored 0.841 on SOL-ExecBench unpinned but 0.702 pinned\dev{} (both are direct-convolution kernels scored against the direct-convolution bound).

Before taking any measurement, \sys{} pins the core and memory clocks (2407 and 13801~MHz on the RTX 5090), and it refuses to run if this fails. The frequency is chosen per device. A value measured for the specific card is preferred, followed by a preset for the model, and then by a fraction of the card's own ceiling; an unfamiliar card is calibrated once under load. A pin left by another process is adopted only when there is evidence for it, either the driver's flag or the record left by a deliberate pin. This precaution is necessary because a recently released card can idle at a clock as high and as steady as that of a pinned one. In one check, 5 of 6 probes reported a pin while the card was running unpinned at about 2.9~GHz\dev. The pin is verified again before each measurement, and every result records the clock at which it was taken. Pinning below the sustainable clock increases wall-clock time by about 13\%, but it yields measurements that are consistent with the bound.

\subsection{Paired comparison}
\label{sec:paired}

Two separate scores of the same kernel, taken in different processes minutes apart, differ by more than the gains available late in a search. On our machine, the between-process variation of the score was 0.3--1.4\%\dev, and a byte-identical kernel measured 1.06\% faster after half an hour\dev. Speedup over a reference timed alongside the candidate is not a safe alternative. On an earlier H100 system, a kernel that was 1.28\x{} slower in absolute time was rated a 9.35\% improvement\dev{} because it had slowed the reference (\S\ref{sec:device}).

For these reasons, \sys{} accepts changes on the basis of neither separate scores nor speedups, and instead compares kernel times directly. A candidate $c$ is judged against its parent $b$ within one process, in interleaved repetitions $b,c,b,c,\ldots$, each of which times every workload. The test statistic is the per-repetition log ratio of geometric-mean kernel times, $d_i=\log(\bar T_{c,i}/\bar T_{b,i})$. The candidate wins if and only if (i)~its estimated gain $e^{-\bar d}-1$ is at least a margin $m$, and (ii)~a one-sided Student-$t$ test of $\bar d<0$ with $n-1$ degrees of freedom reaches the significance level of a $3\sigma$ normal test. The number of repetitions is adaptive (at least 5 and at most 8), and sampling stops once a test centred on the margin is decided. Pairing is effective because neighbouring repetitions share drift. In 22 early verdicts, the median correlation between paired repetitions was $+0.72$, and the median ratio of the paired standard error to the unpaired (Welch) standard error was 0.63\dev. The default margin is 0.2\%, although most rounds analysed in \S\ref{sec:eval} used the earlier defaults of 1\% and 0.5\%.

\subsection{Precision determined by the problem}
\label{sec:precision}

Reducing numerical precision is the easiest way to appear fast. A planner that had not been instructed otherwise proposed an FP16 convolution as its first strategy. \sys{} derives a precision record for each problem in a fresh process, covering input and output types, per-workload tolerances, and whether the reference uses TF32, and it stops a run if a second derivation disagrees with the first. Every benchmark then enforces four rules: (a)~the reference runs with the TF32 settings in the record; (b)~outputs satisfy the per-workload tolerance of SOL-ExecBench; (c)~the error of the candidate against a float64 evaluation of the reference stays within 4\x{} the reference's own error, or below $64\cdot2^{-24}$ in relative $L_2$, both on the scored inputs and on inputs scaled by $2^{16}$ and $2^{-16}$; and (d)~a source scan flags data types narrower than the record allows.

Rule~(c) detects errors that the tolerance does not. An FP16 convolution and an FP16 epilogue both satisfied the tolerance on all 20 workloads but produced infinities at \x$2^{16}$, whereas the four best FP32/TF32 kernels passed all 60 checks\dev. Both FP16 kernels are retained as canaries. A GPU test in the suite asserts that each fails exactly at the \x$2^{16}$ check, that a canary with BF16 storage already fails the tolerance, and that FP32 variants pass. The checks are enforced by default and cost about 1.6~s per task and 0.07~s per benchmark\dev.

\subsection{Restoring device state}
\label{sec:device}

A candidate can change device state that persists after it finishes. On the H100 system, one kernel raised the persisting-L2 reservation in a static initializer and never reset it. The reference subsequently ran 1.64\x{} slower ($1.670\rightarrow2.741$~ms on one workload)\dev, which inflated the candidate's speedup. \sys{} records the device state before a candidate loads and restores it before every reference run, and a candidate that leaks a persisting-L2 setting fails. Per-workload timing alternates the reference and the candidate in five blocks and reduces each to its median. With a desktop rendered on the same GPU, this procedure kept the score within $\pm0.46\%$ under injected one-second bursts, whereas contiguous means shifted it by $\pm18\%$\dev.

\subsection{Scoring every workload}
\label{sec:allworkloads}

A score computed over a hand-picked subset of shapes encourages kernels tuned to that subset. \sys{} therefore scores the geometric mean over all workloads of a problem (20 for problem 002, where an earlier version used 4). Each workload receives a budget of about 250~ms and at least 20 runs, so a full benchmark takes about 30~s.

\section{Search on Paired Gains}
\label{sec:search}

\sys{} performs a tree search over kernel versions that is steered by a model call (\S\ref{sec:llmcontrol}) instead of by Monte-Carlo tree search (MCTS)~\cite{browne2012survey,kocsis2006bandit}. Each node is a kernel, and each edge is the edit of one round, written by the model and accepted or rejected by the paired verdict. We use a tree and not a graph because, in an earlier graph-based variant, no node was ever reached by a second path\dev. The value of a node is obtained by chaining paired gains, $v(c)=v(b)\,(1+g_{bc})$, starting from the measured speedup of its seed. Values along a line are thus derived from paired measurements and not from independent scores. A kernel written by hand enters the tree in the same way as a seed.

\subsection{Reward: standing against the best kernel}
\label{sec:reward}

The reward of a kernel reflects its standing relative to the best kernel in the tree. Let $d$ be the distance, in percent, by which the kernel trails the best value. Its reward is
\begin{equation}
r=\tfrac12\bigl(1+\tanh(-d/3)\bigr),
\label{eq:reward}
\end{equation}
so the best kernel receives 0.5, a kernel that trails by 3\% receives about 0.1, and one that trails by 10\% receives almost 0. While a line is still improving, one of its nodes can instead be assigned the same function of its paired gain over its parent, which prevents a line that starts behind but gains steadily from being neglected. Because the best kernel changes during a run, rewards are recomputed after every round. A discarded child receives a reward of 0.

No decision in the loop depends on the speed-of-light bound. An earlier reward did depend on it, using the share of the headroom between the reference and the bound that a kernel had reclaimed, $(1-1/v)/(1-1/u)$ for a speedup $v$ and a ceiling $u=\operatorname{geomean}_w \Tref(w)/\TSOL(w)$. That reward rests on a hand-written model of operations and bytes, which a new algorithm can invalidate. The direct-convolution count of SOL-ExecBench, for example, allows a Winograd kernel to exceed 1 (\S\ref{sec:setting}). The searches on problem 002 used the earlier reward with the direct count. As a result, every node above the ceiling was capped at 1, and a child that lost 3.1\% scored the same as the best node. The current reward assigns that child about 0.1, compared with 0.5 for the best node. The bound is now used only to report results.

\subsection{LLM control of node selection}
\label{sec:llmcontrol}

The outcomes of edits are bimodal. In our early logs, 42\% of edges lost more than 1\% and 33\% gained more than 1\%\dev. An average can hide the one successful edit of a line among its failures, and \sys{} therefore delegates the choice of node to the model. Before each round, one model call reads a description of the tree. For every node, it receives the value, the reward (Eq.~\ref{eq:reward}), the paired gain over the parent, whether the node won on its focus workload (\S\ref{sec:focus}), and the number of previous attempts, including discarded ones. The call returns the node to be edited next. It may extend the current line, edit an earlier node again, or move to a different line. It is shown neither kernel code nor the speed-of-light bound. We refer to this mechanism as \emph{LLM control}.

LLM control replaces MCTS, which selected nodes by UCT~\cite{kocsis2006bandit} and used the outcomes of earlier edits to decide when to edit a node again. The searches on problem 002 (\S\ref{sec:eval-noise}--\S\ref{sec:endtoend}) used MCTS, whereas those on 14 problems (\S\ref{sec:batch}) were steered by a controller agent that also names a direction for the edit. No matched comparison of the two is available yet (Appendix~\ref{app:experiments}). One motivation for the change is that rules based on visit counts can overlook information that is evident in the tree. In one run under progressive widening~\cite{browne2012survey}, three of four widenings edited a parent again although one of its children had already outperformed it\dev.

\subsection{Two records of the best kernel}
\label{sec:records}

The highest value in the tree and the reported best kernel are tracked separately. A kernel becomes the reported record only through a paired win against the current record, or through a separate score that exceeds it by more than the margin. When the candidate and the record belong to different seed lines, they are timed again side by side. If the two records differ by more than the margin at the end of a run, the run reports the discrepancy. This check was introduced after an earlier best score could not be reproduced.

\subsection{The focus workload}
\label{sec:focus}

All workloads are scored, but each round profiles and judges a single one, namely the workload on which the parent has the lowest speedup over the reference. This is the workload that can contribute most to a geometric mean, whereas ranking by absolute time would always select the largest one. Before this rule was introduced, every round profiled one workload fixed by the task file. On problem 002, a Winograd kernel ran that workload 1.3\x{} closer to its bound than it ran 2\x64\x64\dev. An earlier version of the rule ranked workloads by their distance to the bound, $\log(T_k/\TSOL)$; like the reward, the rule no longer uses the bound.

The focus is retained unless another workload becomes the weakest by at least two points, and it is closed after two rounds in which no candidate improved it by the margin. A child wins if the focus workload is faster by the margin at $3\sigma$ and the task as a whole is not significantly slower. Since each paired repetition already times every workload, this rule requires no additional GPU time. Rewards and the record of the best kernel are still computed over the whole task.

\subsection{Workload groups}
\label{sec:groups}

A single kernel may serve some workloads far worse than others, and for different reasons. On problem 002, for example, small batches provide too few thread blocks, while large batches expose memory passes. When groups are enabled, which is the default, each round works on the group that contains the weakest workload. A group is split when a child fails on the group as a whole but one side of a cut along the shape axes, with at least two workloads on each side, would clear the margin; a second paired verdict must confirm the split. Workloads that a winning child leaves slower than their previous best can be routed back to the kernel that served them best, and the rounds of two groups can run in parallel. A node with several groups is a routed file that dispatches each call to the kernel of its group. At the end of a run, the routed kernel is benchmarked on the whole task and packaged for SOL-ExecBench.

\subsection{Per-workload dispatch}
\label{sec:dispatch}

A kernel may expose configurations, such as split-K factors. Before each benchmark, the harness times every correct configuration on every workload and retains configurations as long as each lowers the geometric-mean time by at least 1\%. It then fits the smallest decision tree over log-shape features that passes a check in which one workload is held out, and keeps the parent's rule unless the new rule is 1\% better. The resulting rule is written into the kernel file as plain Python, so that the evaluator of SOL-ExecBench executes it. Tuning is thereby removed both from the forward pass and from the responsibility of the model.

\section{Planning Round 0}
\label{sec:round0}

In an early run of 21 rounds on problem 002, the seed reached 1.125\x{} the speed of the reference and the run ended at 1.204\x. The seed thus contributed 61\% of the total gain over the reference, and twenty-one rounds of edits contributed 39\% (\S\ref{sec:eval}). The cause is structural. The reference spends 75\% of its GPU time in a vendor convolution, so a line whose seed retains that call can remove at most the other 25\%, which limits the speedup to $1/0.75\approx1.33\times$ for the entire run. Later edits rarely change the algorithm of a seed: none of 136 kernels from later rounds introduced Winograd convolution\dev. Independent samples of one prompt also tended to share the same choice. For these reasons, \sys{} invests deliberately in round~0.

\paragraph{Planned diversity} One planner call receives the measured profile of the reference and the result of a probe that determines what compiles on the machine, for example whether CUTLASS builds. It returns one strategy per seed slot. Each strategy specifies a granularity (A: one hotspot operator; B: several operators and kernels; C: many operators fused into few kernels; D: the whole forward pass rewritten), the operators that are owned, fused, or left to the framework, the algorithm, and an Amdahl ceiling. The document is validated before any draw is made. It must contain the requested number of strategies, and every pair must differ in algorithm, ownership, or fusion plan. Names are normalized before comparison, so that ``CUTLASS implicit-GEMM conv'' and \code{cutlass\_implicit\_gemm} count as one family. The ceiling must be supported by the profile, reduced precision is not permitted, and CUTLASS may be used only where it compiles. An invalid document is requested once more, and any further failure falls back to unplanned draws, so that round~0 never fails because of the planner. By default, two seeds rewrite the whole forward pass (level~D) using different strategies.

\paragraph{Replacing the dominant operator} When a single vendor GEMM or convolution accounts for at least half of the reference's GPU time, at least one seed must replace it. If the planner does not propose such a strategy, one slot is assigned a stock plan that does so while preserving the planner's fusions. The stock plan uses CUTLASS where it compiles and a hand-written implicit GEMM otherwise.

\paragraph{A speed threshold within the session} Seeds are written by agents that use tools. When a seed agent attempts to finish, the harness checks correctness and times the kernel against the eager reference. A seed below 1.0\x{} is returned to the same session with its per-workload speedups and its time per kernel, for up to three chances, and the fastest version is kept. The threshold was introduced because a slow seed can conceal a good design. In one run, a seed that implemented its own convolution scored 0.902\x, and a single later edit raised it to 1.086\x{} (\S\ref{sec:eval}). Under Eq.~\ref{eq:reward}, a seed far behind the best line starts with a reward close to 0, which LLM control takes into account when it selects a line.

\paragraph{Retaining every seed} Each delivered kernel is classified from its source by granularity, calls to framework convolutions, CUTLASS device code, and number of kernels. A draw that contradicts its strategy, or that has a line similarity above 0.6 with an earlier draw, is redrawn once. Seeds become lines of depth~0 under a virtual root that holds no kernel and is never edited. Each seed enters the tree with its own reward, so LLM control can choose from the first round which line to develop, and no measured, working seed is discarded. Draws are written concurrently, while their GPU work is serialized (\S\ref{sec:isolation}).

\section{Anatomy of a Round}
\label{sec:round}

A round narrows the context of the model from the top down, so that each call receives only the information it needs. The round first selects one workload (\S\ref{sec:focus}), then determines where the time of that workload is spent, and finally chooses one to three lanes. Each lane works on its own kernels and plans with a skill that reads the profile from coarse to fine (Fig.~\ref{fig:overview}).

\subsection{Profiling}
\label{sec:profiling}

Each round profiles the selected parent on the focus workload in a fixed order. Nsight Systems~\cite{nvidia2026nsys} runs first and is required, because without its per-kernel table a round cannot determine where time is spent. If it fails twice, the run stops at a resumable point. A \code{torch.profiler} pass then divides the idle time of the GPU by its cause on the host (synchronization, allocation, setup calls, and launch latency). It does so both as seen by the timer of the loop and as seen by that of SOL-ExecBench, which flushes the L2 cache before each call and counts from the start of the first kernel. Finally, one Nsight Compute (NCU)~\cite{nvidia2026ncu} pass covers every launch of one forward pass, up to 256 launches. This includes the kernels declared by the candidate and the library kernels it calls (cuDNN, CUTLASS, and PyTorch elementwise operators).

Rows from NCU are matched to Nsight Systems launches by launch order and not by name, since the two tools print templates differently and the bare name of every CUTLASS kernel is \code{Kernel}. Profiling is restricted to the benchmark's own forward passes; before this restriction, autotuning probes made up 480 of 976 profiled convolution launches\dev. The FFMA count from the same pass identifies the algorithm with which the parent performs its convolutions. An earlier version used this count to adjust the bound of the search, which the search no longer uses (\S\ref{sec:reward}).

The time of a kernel is defined as its \emph{span}, the time during which at least one of its launches is running, and not as the sum of its launches. When a candidate runs the two batch halves of a convolution on two streams, the summed launches (374~\textmu s) exceed the duration of the whole forward pass (276~\textmu s)\dev. The span (247~\textmu s) is the time that a change to that kernel can recover.

\subsection{The machine check}
\label{sec:machinecheck}

A rule engine, which makes no model call, converts the profile into facts and offers.

\paragraph{Limiter supported by stalls} For every kernel of the forward pass, the engine reports occupancy, registers, throughput, bytes per forward pass, and a limiter. The busiest unit (tensor pipe, FMA pipe, DRAM, or L2) is named as the limiter only if the stall reasons of the warps support it, meaning that the matching stall groups account for at least 25\% of stalled cycles or form the largest group. Otherwise, the limiter is whatever the warps are waiting for (latency, MIO, barriers, or the front end). The rule was motivated by a run in which a convolution was classified as L2-bound although memory accounted for only about 12\% of its stalls\dev. The two rounds on that line that attempted to reduce L2 traffic lost 51.1\% and 3.1\%, while its two other rounds gained 21.5\% and 1.6\%.

\paragraph{Design ceiling} When the busiest pipe of the hottest kernel is already near its peak, for example when the tensor pipe is at least 85\% busy while active, the planner is informed that tuning cannot help and that only a change of design can. On SM~12.0, this condition must be computed from pipe utilization. The instruction-based percentage of peak reported by NCU assumes twice the TF32 rate of this GPU, and it read 35\% for a convolution whose tensor pipe was 97.6\% busy while active\dev.

\paragraph{Fusion offers at launch boundaries} For each launch outside the GEMM or convolution, we define its \emph{exposure} as the time it runs alone plus the idle gap that precedes it, expressed as a share of the forward pass. The exposure is an upper bound on what a fusion that removes the launch can recover. A fusion is offered when a removable launch has an exposure of at least 4.5\%. A normalization that needs the statistics of a whole group and writes the output is not considered removable. The planner must state the dependency and estimate the bytes involved before it plans the fusion.

\paragraph{Split signal} A kernel that appears to repeat work receives a fission offer. This applies to a GEMM or convolution that performs at least 1.6\x{} the minimum number of operations of the problem while its busiest unit is less than 60\% busy, and to any other pass whose busiest unit is a compute pipe at 70\% or more.

The planner is free to decline an offer. An earlier design matched each profile against a fixed table that mapped bottleneck cases to permitted methods. We removed it because about 75\% of rounds matched no case, the planner ignored the advisory list in 19 of the 22 rounds in which one existed, and rounds that followed the list (38\% improved, median 1.002\x) did no better than rounds that did not (57\%, 1.015\x)\dev.

\subsection{Lanes}
\label{sec:lanes}

A plan that edits several kernels at once confounds their effects. If one change helps and another harms, the verdict reflects only the sum, and the useful change is lost. A round in \sys{} therefore runs up to three \emph{lanes}. Each lane is a kernel, a fusion, or a split, and is planned, written, and judged independently.

\paragraph{Kernels and time alone} Every kernel function of the parent, together with all of its template instances and launches, forms a separate region. A kernel lane owns exactly one such region, and no kernel belongs to two lanes. A change that spans kernels requires its own type of lane, a fusion or a split. In an earlier design, a model call grouped the kernels that one change would affect; on problem 002, it placed the Winograd convolution, its filter transform, and the finalize kernel of the first GroupNorm in one lane. The \emph{time alone} of a kernel is the time during which its launches run with no other kernel beside them, as a share of the forward pass averaged over workloads. It bounds what a change to the kernel can recover, because time spent alongside the work of another stream may remain hidden behind that work. In the runs of \S\ref{sec:eval}, the \emph{transitions} between kernels (launch order, streams, and persistent buffers) could also form a lane, and 13 of the 25 wins of 1\% or more in our runs were changes of this kind\dev.

\paragraph{Choosing lanes} One model call, which loads the \code{lane-choice} skill, names one to three lanes. Its inputs are each kernel's share of GPU time, the speedup estimated by NCU, the limiter (\S\ref{sec:machinecheck}), the fusions permitted by the launch order, the split signals, the lanes already tried on the line, and a rule-based Amdahl ranking that multiplies each kernel's time alone by the NCU estimate. The NCU estimate is one input among several and does not determine the ranking, since on its own it did not predict which lane would win (\S\ref{sec:skills}). Structural changes take priority, because tuning a kernel that is about to be fused or split is wasted effort. A candidate lane that has missed twice in a row on a line is closed, a fusion may not rejoin kernels that a winning split separated within the last three rounds, and every round runs at least one lane. If the answer fails validation, the run stops at a resumable point.

\paragraph{Running lanes} The planner of each lane receives the data of the round, with the machine check restricted to the facts and offers that concern its own kernels, and plans with its skill (\S\ref{sec:skills}). The writer is told which code belongs to the lane and which is shared. Lanes are written in parallel, benchmarked, repaired if they fail, and judged against the parent as soon as each is ready, with one GPU job running at a time. A scope check confirms that a lane modified only its own kernels. A lane that modified the kernels of another lane is judged but never merged.

\paragraph{Judging a lane on its own kernels} A pass that accounts for 3.4\% of GPU time and becomes 6\% faster changes the forward pass by about 0.2\%, which lies within the margin. A kernel, fusion, or split lane is therefore judged twice: end to end, and on the time of its own kernels within the real forward pass, where stream overlap and the L2 state left by the preceding kernel are preserved. After the timed repetitions, a profiler traces the forward passes of the parent and the candidate in turn on the focus workload. The time of the lane covers every kernel that is not another kernel of the parent, so that renamed or added kernels are attributed to the lane. Tracing follows the timed repetitions because a single profiler session raised the host cost of every later launch in the process by about 0.7~\textmu s\dev.

A lane wins on its kernels when their time is faster by the margin at $3\sigma$ and neither the focus workload nor the whole task is significantly slower. Such a win has effect only within the round. It determines which lanes are stitched, which candidate becomes the child of the round when no lane won end to end, when attempts stop, and whether the lane records a miss. The child joins the tree with its paired gain over the parent, and only an end-to-end paired win updates the record of the best kernel.

\begin{figure}[t]
\centering
\begin{tikzpicture}[
  box/.style={draw,rounded corners=2pt,align=center,font=\boxfont,text width=43mm,inner sep=3pt},
  gpu/.style={box,fill=black!11},
  arr/.style={-{Stealth[length=4pt]},semithick},
  lab/.style={font=\figfont,align=left}, node distance=3mm]
\node[box] (n1) {Load the \code{ncu-drilldown} skill};
\node[box,below=of n1] (n2) {\textbf{Hypothesize the kind of bound}: compute, memory, latency, or underfilled, from GPU Speed Of Light and Scheduler Statistics};
\node[box,below=of n2] (n3) {\textbf{Test it with the branch guide}: state what would confirm and refute it, then open the readings that decide it};
\node[box,below=5mm of n3] (n4) {\textbf{Narrow it, coarse to fine}: the unit, level, or launch responsible, and whether its work or bytes are needed};
\node[gpu,below=of n4] (n5) {\textbf{Locate it in the code}: one source-level NCU pass, cached};
\node[box,below=of n5] (n6) {\textbf{Plan} (\code{planner} skill): one mechanism from the diagnosis, evidence by NCU section, predicted metrics};
\node[gpu,below=of n6] (n7) {Write, benchmark and repair, scope check, paired verdict against the parent};
\node[box,below=8mm of n7] (n8) {\textbf{Re-plan} from the analysis and the measured attempts, no tools};
\foreach \i/\j in {n1/n2,n2/n3,n4/n5,n5/n6,n6/n7} \draw[arr] (\i) -- (\j);
\draw[arr] (n3) -- node[right,lab] {confirmed} (n4);
\draw[arr] (n7) -- node[right,lab] {lost; lane has\\$\ge$50\% of GPU time} (n8);
\draw[arr] (n3.west) -- ++(-.3,0) |- node[pos=.25,left,lab,align=right] {refuted:\\test the kind\\suggested} (n2.west);
\draw[arr] (n4.east) -- ++(.3,0) |- node[pos=.25,right,lab] {stop when the\\bottleneck is\\identified} (n6.east);
\draw[arr] (n8.east) -- ++(.3,0) |- node[pos=.25,right,lab] {$\le$3\\attempts} (n7.east);
\end{tikzpicture}
\caption{Steps within one kernel lane. The planner loads the \code{ncu-drilldown} skill, forms a hypothesis about the kind of bound from the Speed Of Light section, and tests it with the corresponding branch guide. A refuted hypothesis suggests the next one. The planner then narrows the confirmed kind from coarse to fine, stops at the step that identifies the bottleneck, and plans one change with the \code{planner} skill. If the first version of a kernel lane that accounts for at least half of the GPU time loses, it is re-planned from the same analysis, without tools, at most three times. Shaded steps run on the GPU, one job at a time.}
\label{fig:lane}
\end{figure}
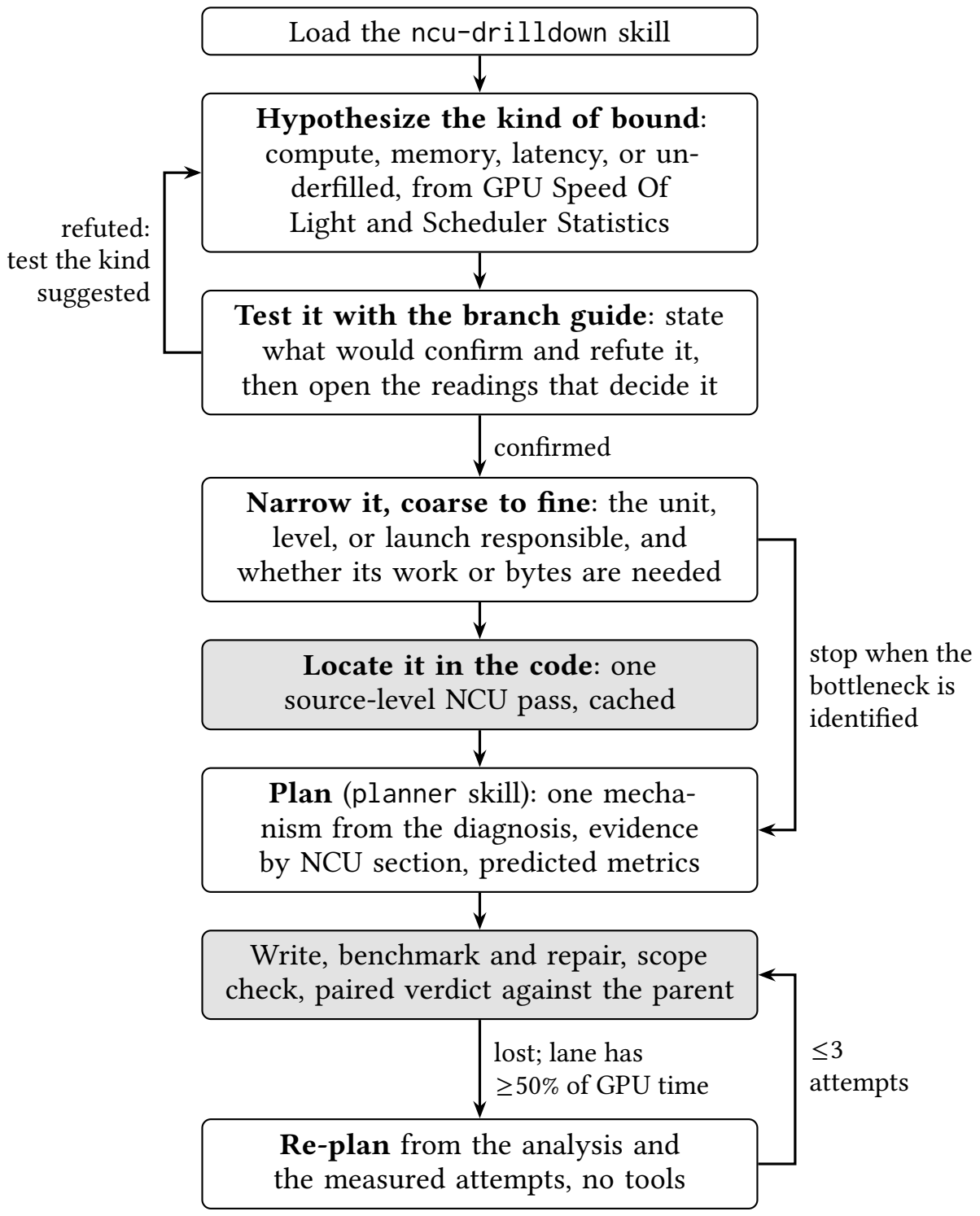

\subsection{Skills for top-down planning}
\label{sec:skills}

The choice of lanes determines where a round works but not how. In a run that preceded the skills, lane planners received the whole profile of the round and the summary of the machine check. An audit of the three lanes that needed further attempts found that every writer had followed its plan faithfully but that the mechanism named in the plan was wrong in two cases\dev. In round~4 of that run, a convolution lane measured $-$35.6\%. Its three further attempts, each a new writer call on the same plan with the NCU readings of the losing kernel, measured $-$35.6\% to $-$35.7\%, and two of them attributed the loss to register spills that the compiled kernels did not contain\dev. \sys{} therefore equips every lane planner with a skill that locates the bottleneck from coarse to fine within its lane, and it places the rules for writing a plan in a separate skill.

\paragraph{Contracts and skills} Every model call carries its contract in its prompt, that is, its role, its input blocks, and its answer format. With the exception of LLM control, each call also takes its method from a skill. Eleven skills cover these calls (Table~\ref{tab:code}). Seed strategies and the seed writer serve round~0, and one skill governs the choice of lanes. Kernel lanes use \code{ncu-drilldown} and fusion lanes use \code{fusion-decision}, each followed by the \code{planner} skill. Further skills cover the kernel writer, failure diagnosis, and repair. Two skills are optional: \code{gpu-features} is loaded only when a change could use a hardware feature such as the tensor memory accelerator (TMA), and \code{cutlass} only when the kernel uses CUTLASS.

\paragraph{Scope} A skill operates within a lane that has already been chosen. Whether a lane deserves a round is decided when lanes are chosen (\S\ref{sec:lanes}). No step of a skill weighs the lane against the rest of the forward pass, and every threshold is expressed as a share of the lane's own time.

\paragraph{Hypotheses and evidence} The \code{ncu-drilldown} skill identifies the bottleneck by testing hypotheses against evidence and not by applying fixed rules (Fig.~\ref{fig:lane}). The first hypothesis concerns the kind of bound. A kernel may be bound by \emph{compute} (an SM pipe or instruction issue), by \emph{memory} (DRAM, L2, or L1/shared memory), or by \emph{latency} (resident warps waiting for something that no busy unit explains), or it may be \emph{underfilled} (SMs without work for much of the kernel's duration). The planner forms its hypothesis from the GPU Speed Of Light and Scheduler Statistics sections of NCU, states what would confirm and what would refute it, and only then reads the evidence that decides it. Throughput is considered first. A unit at its roof determines the kind of bound regardless of what the warps are waiting for, and Warp State Statistics are decisive only when a busy unit is below its roof. A refuted hypothesis suggests the next one, and when both compute and memory are busy, the planner tests both.

Each kind has a branch guide that describes what points to it, what overrides that evidence, what confirms and refutes it, and how to narrow it once confirmed. The narrowing proceeds from coarse to fine: which unit, level, or launch is responsible, whether its work or bytes are necessary, and where in the code the cause lies. A guide ends in a table of named diagnoses (such as \textsc{tensor math at roof}, \textsc{L2 re-reads}, \textsc{dependent arithmetic chains}, and \textsc{too few CTAs}), each with its usual mechanism, and the analysis stops at the step that identifies one.

\paragraph{Read-only tools} The tools run on the host alongside the harness and not in the agent's shell. Three of them read the NCU pass of the round. \code{ncu\_overview} reports the Speed Of Light, each unit relative to its own peak, the launch configuration, and occupancy; \code{ncu\_work} reports the instruction mix, bytes, and access patterns; and \code{ncu\_stalls} reports what the warps wait for. \code{ncu\_source} runs one source-level NCU pass on the kernel, in the GPU queue and under the clock pin, and caches the result. It divides stall samples among the prologue, main loop, and epilogue, and divides the samples of the loop by kind of instruction. It also lists the hottest CUDA lines and SASS instructions, bank conflicts and uncoalesced sectors with their lines, and any local-memory instructions, which establish whether registers spill. \code{ncu\_section} displays NCU's own text for a section of that pass, and \code{branch\_guide} returns the guide for one kind of bound, since the Skill tool is the planner's only built-in tool. No tool states a verdict, a diagnosis, or a next step, and none refuses a call because of its order.

Until 12 November 2026, the skill followed four fixed levels whose tools printed verdicts and enforced their order. The thresholds of these levels misclassified kernels near the boundaries. A kernel was labelled latency-bound when both compute and memory were below 60\% of peak, yet 28 of the 30 kernels classified in this way had idle SMs, owing to grids of a single cooperative thread array (CTA), tail waves, or kernels lasting only a few microseconds. The thresholds (a unit at its roof at 80\% of peak, SMs idle below 85\% active, and a wait group that accounts for a quarter of the stalled cycles) now appear in the guides as reference points and not as cutoffs. Two NCU passes of the same kernel differ by up to about 5 points, so a reading close to a threshold requires judgment. The \code{fusion-decision} skill still takes a fusion lane through four fixed levels: gain, boundary, cost, and room.

\paragraph{From a reading to a plan} The \code{planner} skill converts the diagnosis into one change and takes the mechanism from the corresponding row of the guide. \textsc{Tensor math at roof} calls for fewer matrix multiply-accumulate instructions (MMAs), \textsc{DRAM bandwidth at roof} for fewer bytes, \textsc{dependent arithmetic chains} for more independent work per warp, \textsc{barrier waits} for double buffering or producer and consumer warps, and \textsc{too few CTAs} for more CTAs. Four rules apply in every branch. A plan may not address a refuted hypothesis; for example, it may not propose a memory fix when the stalls have ruled memory out, even if memory appears busy. It may not direct more work through a unit that is already at its roof. It may not predict a gain beyond the speed-of-light bound without reducing the amount of work. Finally, it may not make a claim that no reading supports, such as a spill fix when the code contains no local-memory instructions, or a full pipe when the measured busy share is not close to the roof.

A plan names one mechanism, cites its evidence together with the NCU section from which each number was taken, and rules out one alternative using that alternative's own numbers. It predicts the change in at least two metrics (for example, ``Warp State Statistics: Wait 33\% of stalled cycles $\rightarrow$ under 20\%'') and sets a limit on what must not deteriorate. A later NCU pass can then verify that the mechanism took effect, in addition to whether the time changed. The checklist of the plan begins at the location identified by the analysis, which is a code region, a kind of instruction, or a line, or the unit itself if the analysis stopped before reaching the code. NCU's own rule findings and estimated speedups may support a plan but cannot justify it alone. Over 62 kernel lanes of the October runs, they did not predict which lane won (at best an AUC of 0.56 and a Spearman correlation of 0.06 with the paired gain), and on winning lanes they overstated the gain about 13-fold.

The plan also records the analysis as a log of hypotheses. For each hypothesis, the log contains what would confirm and refute it, the readings that decided it, and the outcome. It then lists the confirmed kind of bound, the diagnosis, the location in the code, how far the analysis proceeded, and why it stopped. Two checks tie the log to NCU. A call that examined a kernel without opening any of its NCU sections is returned once, so that it can open the sections on which its evidence rests and verify its numbers. The round also records every number cited in the log that does not appear in a tool answer or a prompt.

\paragraph{Loading skills} The skills are Agent Skills in a local plugin of the repository. Each lane planner call enables that plugin with only its own skills, gives the agent the Skill tool as its only built-in tool, and loads no user or project settings (\S\ref{sec:isolation}). The planner loads the skill itself, and the drill-down tools refuse to respond until it has done so. The system prompt of the lane planner is that of the round planner without the sections on choosing a target and writing a plan, whose rules now reside in the skills. A test maps each rule of those sections either to a skill or to the reason it was dropped; the choice of a target, for instance, is now made when lanes are chosen. Outside the loop, the same skills can be loaded manually in Claude Code.

\paragraph{Re-planning from measured attempts} When the first version of a kernel lane that accounts for at least half of the GPU time runs, stays within its lane, and loses, the lane receives up to three further attempts. The diagnosis is not repeated. Each re-plan receives the results of the analysis and the evidence of the first plan, loads the skill, and has no drill-down tools. It is shown every earlier attempt (plan, base, result, and the registers and spills reported by the compiler) as well as the metric changes predicted for the last attempt beside those measured by NCU. It then interprets the last attempt in one of three ways. If the predicted metrics did not change, the plan was not carried out, and the missing steps are planned. If they changed but something else deteriorated, the attempt had a side effect, which is to be undone or avoided. If the mechanism took effect without a gain, the diagnosis named the wrong limit, and the lane stops.

Each re-plan builds either on the fastest version so far or on the parent, so that an attempt can discard the change that caused a loss. The attempts in round~4 described above, which only repeated the writer call, could not do this. Attempts also stop at the first win, after an attempt that falls within noise of the version on which it was built, and after the third attempt.

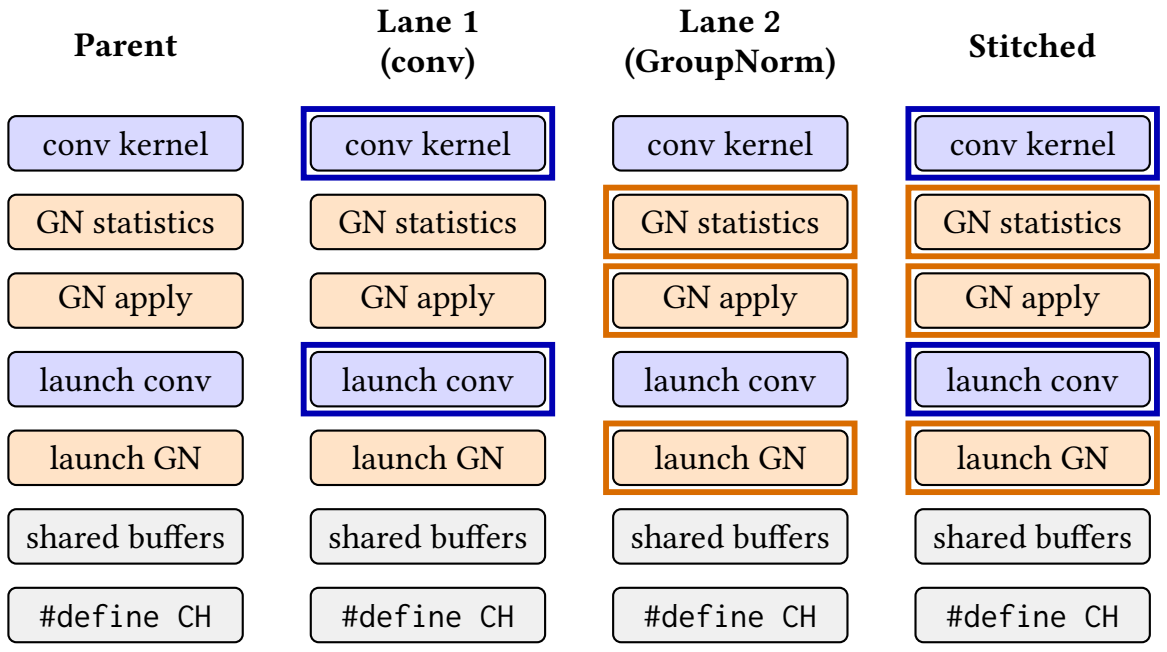
\begin{figure}[t]
\centering
\begin{tikzpicture}[
  pc/.style={draw,rounded corners=1.5pt,minimum width=15.5mm,minimum height=3.6mm,font=\figfont,inner sep=0pt},
  conv/.style={pc,fill=blue!15}, gn/.style={pc,fill=orange!22}, sh/.style={pc,fill=black!6},
  cb/.style={draw=blue!70!black,line width=1.1pt}, co/.style={draw=orange!85!black,line width=1.1pt}]
\foreach \c/\t in {0/{Parent},1/{Lane 1\\(conv)},2/{Lane 2\\(GroupNorm)},3/{Stitched}}
  \node[font=\figfont\bfseries,align=center] at (\c*2.0,.65) {\t};
\foreach \c in {0,1,2,3} {
  \node[conv] (k\c) at (\c*2.0,0) {conv kernel};
  \node[gn] (s\c) at (\c*2.0,-.52) {GN statistics};
  \node[gn] (p\c) at (\c*2.0,-1.04) {GN apply};
  \node[conv] (l\c) at (\c*2.0,-1.56) {launch conv};
  \node[gn] (g\c) at (\c*2.0,-2.08) {launch GN};
  \node[sh] at (\c*2.0,-2.60) {shared buffers};
  \node[sh] at (\c*2.0,-3.12) {\code{\#define CH}};
}
\foreach \n in {k1,l1,k3,l3} \draw[cb] ($(\n.south west)+(-.04,-.04)$) rectangle ($(\n.north east)+(.04,.04)$);
\foreach \n in {s2,p2,g2,s3,p3,g3} \draw[co] ($(\n.south west)+(-.04,-.04)$) rectangle ($(\n.north east)+(.04,.04)$);
\end{tikzpicture}
\caption{Stitching two winning lanes. Colour indicates the owner of each piece (blue: convolution lane; orange: GroupNorm lane; grey: shared), and a thick outline marks a piece that the lane changed. Each lane may change only its own pieces. The stitched kernel takes each lane's pieces from that lane and every shared piece from the parent.}
\label{fig:stitch}
\end{figure}

\subsection{Recombining lanes by code ownership}
\label{sec:stitch}

Winning lanes must be combined into a single kernel. A textual three-way merge fails on these files because every launch, allocation, and stream resides in one host function; only 14 of 53 pairs of sibling kernels in our runs could be merged by rule\dev. \sys{} instead divides the CUDA source into pieces. A piece is a top-level unit (a kernel, a device or host function, a macro, a type, or a declaration) or, for a host function that launches the kernels of several owners, an individual statement, including statements within its lambdas, loops, and branches. Each piece is assigned one or more owners. A kernel belongs to the lane that holds it, and a launch helper to the owner of what it launches. A statement belongs to the owners of the kernels it launches or of the values it names, and a library call to the lane that holds that library kernel; code that names \code{cutlass::}, for example, belongs to the lane of the CUTLASS convolution.

A lane that changed only its own pieces is stitched in piece by piece (Fig.~\ref{fig:stitch}). A lane that modified shared code becomes the base. A lane that cannot be placed is passed to a three-way merge and, in case of conflict, to one model call that applies the diff of the lane to the merged file; the result is rejected if it exceeds twice the size of the lane's own change. The merged kernel is benchmarked and judged like any lane. On 294 of 315 saved kernels, reassembling the pieces reproduces the source byte for byte\dev.

\subsection{Writing and repairing}
\label{sec:writing}

The writer produces its kernel in a single reply without tools, which in an earlier phase yielded a running kernel on the first attempt in 50 of 52 rounds\dev. A kernel that fails the benchmark receives one repair with tools in the same round, limited to ten turns. If it still fails, or if the repair returns the parent, the child is discarded and receives a reward of zero. Compiler settings are not the responsibility of the model. Prompts forbid register limits, scheduling flags, and unroll sweeps, and an optional finishing pass tunes the final winner with NVIDIA's CompileIQ~\cite{nvidia2026compileiq}. The tuned version is retained only if it wins a paired verdict at a margin of 1\%.

\section{Isolation and Concurrency}
\label{sec:isolation}

Several agents are active at the same time, including seed draws, lanes, and repairs, and each will read whatever is available to it. Two kinds of leak can alter results: the kernel of one branch may influence the prompt of another, and the GPU work of one process may coincide with the measurement of another.

\paragraph{A sandbox for each agent call} Agents that use tools run their command-line interface (CLI) under bubblewrap~\cite{bubblewrap} in a mount namespace. The namespace contains only the agent's own working directory, which is the sole writable location, together with the toolchain, the CUTLASS headers, a GPU shim, and the GPU devices. The directories of other agents, the results of the run, the build cache, and the rest of the home directory do not exist inside it, and \code{/tmp} is private to each call. An earlier path fence based on a deny list was routinely bypassed, with 32 of 34 recorded agent sessions accessing a path outside their working directory\dev. The configuration directory of the agent is a temporary file system into which only read-only settings are bound, and the agent supplies its own credential. This arrangement was adopted after sharing the operator's configuration directory once led to the deletion of 49 transcript directories\dev. By default, a run refuses to start without the sandbox.

\paragraph{Prompts restricted to ancestry} The prompts of a round describe only the path from the seed to the node being edited. They contain no code, profile, or plan of a sibling, and no kernels or scores from another line. Earlier attempts at the same node appear in compact form (method, expected change, and paired result), so that the planner does not repeat them. Every outgoing prompt is checked for the names of kernels that are not on the path of the node. Two decisions remain global: which line receives the next round, and which kernel is best. LLM control (\S\ref{sec:llmcontrol}) makes the first of these from scores and outcomes and passes on only the node it selected, so that no content of one line reaches another.

\paragraph{A gate within the agent's session} When a writer that uses tools attempts to end its turn, a hook applies the correctness check of the harness to the kernel in its final message. The check covers every workload and includes the tests for uninitialized memory and device state. Any failure is returned to the same session with the error of the harness, so that the agent can correct it while its files and builds are still in place. After five refusals, which is below the CLI's own limit of eight, the kernel proceeds to the official benchmark as it is. The gate also refuses a submission that is identical to the parent, and it ends the call as an environment fault if the parent fails as well.

\paragraph{Parallel generation, serialized measurement} GPU work from the harness is queued on an in-process turnstile and a cross-process file lock. Agents also compile and time their own experiments; one seed agent spent about 25 of its 31 turns in this way\dev. A \code{sitecustomize} shim injected into each agent acquires the same lock when the agent first initializes CUDA, and not when it imports PyTorch, so that compilation, which is CPU work, can still overlap. The shim refuses to run without serialization, and every acquisition is logged.

\paragraph{Further precautions} Agent calls run with the automatic memory of the CLI disabled, because a planner once quoted the operator's own notes from a memory file that no prompt contained. Extensions are named by a hash of their build inputs, so that an unchanged kernel is never rebuilt. In one run, 31 of 34 builds (about 13 of 79 minutes) had been avoidable\dev.

\section{Evaluation}
\label{sec:eval}

The results in \S\ref{sec:eval-noise}--\S\ref{sec:endtoend} concern problem 002. They come from searches steered by MCTS and are recomputed from files in the repository, namely run logs, stored paired verdicts, checkpoints, and SOL-ExecBench traces. Section~\ref{sec:batch} adds 14 problems searched under LLM control. Every SOL score uses the Winograd-counted bound $\TSOLW$ of \S\ref{sec:setting}. Verdicts used the margin in force at the time, which was mostly 1\% and, from mid-October, 0.5\%. None of the comparisons is a controlled ablation under a fixed budget; Appendix~\ref{app:experiments} lists the ablations that are needed.

\subsection{Can the harness resolve sub-percent differences?}
\label{sec:eval-noise}

\begin{table}[t]
\caption{Measurement checks (RTX 5090, clocks pinned, desktop on the integrated GPU). Bands are $\pm2\sigma$ over fresh processes. SOL scores use the Winograd-counted bound.}
\label{tab:checks}
\footnotesize
\begin{tabular}{@{}p{0.46\columnwidth}p{0.49\columnwidth}@{}}
\toprule
Check & Result\\
\midrule
Kernel vs.\ its own copy: 15 paired verdicts, 8 repetitions each & mean $+0.002\%$, sd 0.007\%, max $+0.017\%$; significant at $3\sigma$: 0/15\\
Same, with CPU compilation running (margin 0.5\%) & quiet $+0.006\%$, loaded $+0.003\%$ (sd 0.015\%); accepted 0/3, 0/3\\
Unchanged kernel, 12 fresh processes & score $\pm0.024\%$; widest workload $\pm0.20\%$\\
Same, two later 4-process checks & score $\pm0.014\%$, $\pm0.04\%$; widest $\pm0.26\%$, $\pm0.30\%$\\
Best kernel, locked SOL-ExecBench passes & 0.7910, 0.7910, 0.7909; next day 0.7901, 0.7894, 0.7895\\
Precision canaries (GPU test) & FP16 convolution and FP16 epilogue fail at \x$2^{16}$; BF16 storage fails tolerance; FP32 variants pass\\
\bottomrule
\end{tabular}
\end{table}

We compared a kernel with a copy of itself in 15 paired verdicts. The mean difference was $+0.002\%$ with a standard deviation of 0.007\%, and the $3\sigma$ test did not reject in any case (Table~\ref{tab:checks}). The default margin of 0.2\% corresponds to about 30 of these standard deviations. Compiling other kernels on the CPU during a verdict, as concurrent lanes do, did not affect the result. When an unchanged kernel was measured again in fresh processes, the 20-workload score stayed within $\pm0.024\%$ and every workload within $\pm0.20\%$. Three locked SOL-ExecBench passes of the kernel that was best at the time (n0026) scored 0.7909--0.7910. Three further passes on the next day scored 0.7894--0.7901, which is 0.18\% lower. These figures apply when nothing else runs on the GPU. With the desktop rendered on the same GPU, 3 of 15 comparisons in an earlier null test were significant at $3\sigma$\dev. We therefore moved the display to the integrated GPU and now check the noise floor before relying on a run.

\subsection{How much does round 0 decide?}
\label{sec:eval-round0}

In an early run of 21 rounds (August, Claude Opus~5, scored on four workloads), the seed reached 1.125\x{} and the run 1.204\x, so that the seed supplied 61\% of the gain over the reference. In a later run (20 workloads, clocks locked), a Winograd seed reached 1.468\x, and two edits raised it to 1.811\x{} ($+21.5\%$ and $+1.6\%$, paired). In this case, the seed supplied 58\% of the gain as well as the design within which both edits worked. Two individual cases illustrate the purpose of the speed threshold. In one run, a seed that implemented its own convolution scored 0.902\x, and one edit, which undid a fused normalization pre-pass, raised it to 1.086\x{} ($+20.3\%$). In another, a seed held to a threshold of 1.3\x{} progressed from 0.877\x{} to 0.923\x, 1.037\x, and 1.078\x{} over its three chances in one session.

\subsection{Do the offers of the machine check indicate wins?}
\label{sec:eval-offers}

\begin{table}[t]
\caption{Fusion and split rounds in the October runs, grouped by whether a rule would offer them. Gains are paired verdicts against the parent. The fusion threshold and the split thresholds were set on these rounds and are therefore evaluated in sample.}
\label{tab:offers}
\footnotesize
\begin{tabular}{@{}p{0.42\columnwidth}lp{0.36\columnwidth}@{}}
\toprule
Rounds & Won & Paired gains (\%)\\
\midrule
Fusion of a launch with exposure $\ge4.5\%$ & 5 of 5 & $+2.92$, $+2.92$, $+2.95$, $+3.27$, $+3.32$\\
Other fusion rounds & 3 of 43\dev & $+1.03$, $+1.21$, $+1.57$\\
Fusions offered by the earlier name-based rule & 0 of 5 & $+0.14$, 0.00, $-0.84$, $-1.78$, $-4.80$\\
Split rounds on parents that the signal flags & 5 of 5 & $+6.73$, $+12.87$, $+20.27$, $+28.05$, $+28.19$\\
\bottomrule
\end{tabular}
\end{table}

Table~\ref{tab:offers} re-examines the October runs. All five fusion rounds in which the removed launch had an exposure of at least 4.5\% won, by 2.9--3.3\%. Three other fusion rounds won, by at most 1.6\%. The five wins above the threshold all resulted from the same change on similar parents, namely folding the residual addition into the apply pass of GroupNorm. The earlier rule, which offered fusions by kernel name, made five offers, none of which won. The five split wins came from four seed parents, all of which are flagged by the split signal. These results show that the signals describe past wins but not that they predict new ones, since the thresholds were chosen on the same rounds. We have not yet checked whether the split signal also fires on parents for which splitting did not help. The stall-supported limiter of \S\ref{sec:machinecheck} rests on a single line, on which the two rounds that targeted L2 traffic lost 51.1\% and 3.1\% while the two other rounds won.

\subsection{Do lanes help?}
\label{sec:eval-lanes}

\begin{table}[t]
\caption{Evidence for lanes: paired gains (\%) against the parent of each round.}
\label{tab:lanes}
\footnotesize
\begin{tabular}{@{}p{0.46\columnwidth}p{0.49\columnwidth}@{}}
\toprule
Setting & Result\\
\midrule
\multicolumn{2}{@{}l}{\textit{Pilot: one parent, two draws per arm}}\\
Convolution lane alone & $+1.00$, $+3.51$\\
GroupNorm lane alone & $+0.79$, $+1.30$\\
One plan changing both & $-6.66$, $-0.28$\\
Merges of lane pairs & $+1.74$, $+2.29$, $+3.65$, $+4.02$\\
\midrule
\multicolumn{2}{@{}l}{\textit{Loop runs with lanes enabled}}\\
5 lane rounds from a 2-stream kernel & accepted $+0.09$, $+0.62$ (merge of lanes $+0.09$, $+0.38$), $+0.06$; $+0.78$ in total\\
10 lane rounds from the hand-tuned kernel & best $+3.64$ ($+2.94$, then $+0.68$)\\
1 parallel group round from that run & groups $+1.18$ (12 workloads), $+1.89$ (8); whole task $+1.48\pm0.01$\\
5 rounds, lanes in 2 parallel groups, from that kernel & whole task $+1.11$, $+0.38$, $+0.94$, none, $+0.92$; a merge of two winning lanes in 3 of 8 group wins\\
\bottomrule
\end{tabular}
\end{table}

In the pilot (Table~\ref{tab:lanes}), every draw of a convolution lane or a GroupNorm lane was faster than the parent, as was every merge of a convolution draw with a GroupNorm draw (mean $+2.9\%$). In contrast, both draws of a single plan that was asked to change both kernels were slower (mean $-3.5\%$). The pilot is small, with one parent and two draws per arm, and two of its draws, one GroupNorm lane and one combined plan, also changed a third kernel.

In loop runs with lanes enabled, the merge of two lanes that had won separately was the largest accepted step of one run ($+0.62\%$, from $+0.09\%$ and $+0.38\%$), and ten lane rounds improved a hand-tuned kernel by 3.64\%. One round with two workload groups in parallel won in both groups and gained 1.48\% on the whole task in 14.9 minutes; the node records of that run were repaired by hand afterwards. A run of five rounds from the resulting kernel, with lanes inside both groups, won four rounds ($+3.4\%$ on the whole task, paired) and produced the best kernel of the search. In three of its eight group wins, the child of the round was a merge of two winning lanes, and each merge was faster than either of its lanes alone. None of these runs has a matched arm without lanes.

\subsection{How does the drill-down skill behave in a run?}
\label{sec:eval-skill}

\begin{table}[t]
\caption{The drill-down skill in its first run: four rounds, two workload groups in parallel (4 and 16 workloads), and three lanes per group round. Gains are paired verdicts (\%) against the parent of the round on the workloads of the group. Tokens are input tokens per call.}
\label{tab:skill}
\footnotesize
\begin{tabular}{@{}p{0.29\columnwidth}p{0.66\columnwidth}@{}}
\toprule
Measure & Result\\
\midrule
\multicolumn{2}{@{}l}{\textit{Analysis: 16 kernel lanes (8 convolution, 8 final GroupNorm pass)}}\\
Skill loaded & 24 of 24 lane planners; 13 of 13 re-plans\\
Levels read & every level in all 16\\
Roof verdict & convolution below roof 8; GroupNorm pass \textsc{at roof} on DRAM (85--94\%) 4, below roof 4\\
Stall limiter & convolution: latency 8 (dependency 7, barrier 1); GroupNorm pass: DRAM 8\\
Source level & main loop 72--87\% of stall samples; local memory in none\\
Source pass & 2.4--5.0~s on the GPU; 4 of 16 from the cache\\
\midrule
\multicolumn{2}{@{}l}{\textit{Outcomes}}\\
Convolution lanes & first version won 2 of 8 ($+0.77$, $+0.42$); attempts in the other 6: a win in 4 ($+0.31$, $+4.57$, $+2.22$, and $+0.01$ with the focus workload $+0.46$), diagnosis refuted after one attempt in 1, three losing attempts in 1\\
GroupNorm-pass lanes & end-to-end win 1 of 8 ($+0.54$); a win on its own kernel time only, 1 more\\
Transitions lanes & won 2 of 8 ($+0.26$, $+0.64$)\\
Run & $+5.33$ on the 4-workload group, $+4.33$ on the 16-workload group (chained)\\
\midrule
\multicolumn{2}{@{}l}{\textit{Cost}}\\
Kernel-lane planner & 248--371k tokens, 7--8 turns\\
Transitions planner & 109--138k tokens, 4 turns (skill, no tools)\\
Re-plan; writer & 127--165k tokens; 27--59k tokens\\
Round & 22--45 minutes of wall time\\
\bottomrule
\end{tabular}
\end{table}

The skills and the re-planned attempts have been used in three runs (2 and 3 November). Table~\ref{tab:skill} summarizes the first of these, which consisted of four rounds with two workload groups in parallel and three lanes in each group round (the convolution, the final GroupNorm pass, and the transitions), or 24 lanes in total. The run started from the best kernel of a later search. Every planner loaded its skill, and every kernel-lane planner read every level for its kernel. The readings were stable across rounds. The convolution remained below its roof, with warps waiting on fixed-latency dependencies. The GroupNorm pass was at the DRAM roof on the large workloads and limited by DRAM, though below the roof, on the small ones. No kernel contained local-memory instructions, and no plan or re-plan named register spills as its bottleneck. These runs used the first version of the skill, which followed four fixed levels with verdicts such as \textsc{at roof}; the version described in \S\ref{sec:skills} replaced it on 12 November 2026.

Two cases illustrate how plans used the analysis. In the four lanes where the GroupNorm pass was found to use 85--94\% of DRAM bandwidth, every plan cited that verdict. Three of the plans worked around it, by changing the access order, adding a barrier in the prologue, or modifying the tail of the grid, and did not win end to end. The fourth reduced the number of bytes, as the rule for \textsc{at roof} requires. It drops lines of the second convolution's output from L2 after their last read, so that they are never written back to DRAM. This was the only GroupNorm-pass lane of the run to win end to end ($+0.54\%$, with a gain of 9.9\% on its own kernel). In one convolution lane, an attempt lowered the stall that its re-plan had targeted, as predicted (long-scoreboard stalls fell from 0.10 to 0.08 and from 0.12 to 0.10 in the two template instances of the kernel), but still lost 0.47\%. The next re-plan interpreted this result as a refuted diagnosis, because two ways of hiding the same load had each lowered the stall without reducing the time. The lane then stopped without a further write and benchmark.

Most of the progress on the convolution came from the later attempts. First versions lost in six of eight convolution lanes, and in four of these a re-planned attempt won. These wins include the largest step of the run ($+4.57\%$ on the small-workload group) and the convolution half of the round that stitching turned into $+3.27\%$. Twelve of the thirteen re-plans returned to the parent and thereby dropped the change that had lost. The analysis is costly in both tokens and time. A kernel-lane planner read 2--3 times as many tokens as the transitions planner, which loads the skill without tools, and rounds took 22--45 minutes, compared with a median of 8.0 minutes in the run of ten lane rounds (\S\ref{sec:endtoend}). The run has no matched arm without the skill, and the kernels of both lanes had already been tuned by earlier runs.

\begin{table}[t]
\caption{Kernel lanes on the Winograd line with and without the drill-down skill: two runs without it (27 and 30 October) and three with it (2 and 3 November). A lane wins at a paired gain of at least 0.2\% on its own workloads. The groups are not matched, since the runs with the skill started from faster parents and assigned one kernel to each lane.}
\label{tab:across}
\footnotesize
\begin{tabular}{@{}lrr@{}}
\toprule
Kernel lanes & Without & With\\
\midrule
Convolution, won on the first version & 8/17 & 3/14\\
Convolution, won after re-planned attempts & 12/17 & 7/14\\
GroupNorm pass, won & 1/9 & 3/14\\
\bottomrule
\end{tabular}
\end{table}

\paragraph{Comparison across runs} Table~\ref{tab:across} counts kernel lanes on the same line of Winograd kernels in runs that re-planned losing lanes. A lane is counted as won when its paired gain over its parent, on its own workloads, is at least 0.2\%. Convolution lanes won with 8 of 17 first versions without the skill and 3 of 14 with it, and in 12 of 17 cases compared with 7 of 14 once re-planned attempts are included. GroupNorm-pass lanes won 1 of 9 without the skill and 3 of 14 with it, each by a few tenths of a percent. The runs differ in more than the skill. Those with the skill started from faster kernels (2.17\x{} and 2.38\x{} over eager PyTorch, compared with 1.98\x) and assigned a single kernel to each lane instead of a region of several. This history therefore does not show that the skill increases the share of winning lanes. It shows only that the analysis is carried out and that plans are based on it. A matched ablation from the same parents is the next experiment (Appendix~\ref{app:experiments}).

\subsection{End-to-end results and cost}
\label{sec:endtoend}

\begin{table}[t]
\caption{Kernels on problem 002 and three baselines, named by their node in the search tree. Loop: geometric-mean speedup over eager PyTorch in the timer of the loop, over all 20 workloads (4 for the August kernel); on CUDA 13.4 it reads about 3\% high (see text). Lat.: geometric-mean latency in ms over the 20 workloads in the SOL traces. SOL: SOL-ExecBench score with clocks locked, against the Winograd-counted bound (\S\ref{sec:setting}), as the mean of 3--4 passes; n0029 and n0030 were each measured in one session beside their parent. \x$T_b$: geometric-mean speedup over the fastest PyTorch implementation, from the same traces. A dash indicates that a value was not measured or that no SOL traces were stored.}
\label{tab:kernels}
\footnotesize
\setlength{\tabcolsep}{3pt}
\begin{tabular}{@{}p{0.245\columnwidth}p{0.325\columnwidth}rrrr@{}}
\toprule
Kernel & Origin & Loop & Lat. & SOL & \x$T_b$\\
\midrule
Eager reference & PyTorch & 1.000 & 3.082 & 0.456 & 0.88\\
TensorRT 11.4 & whole block, TF32 & -- & 2.883 & 0.477 & 0.94\\
Fastest PyTorch ($T_b$) & best of 4 per workload & -- & 2.696 & 0.500 & 1.00\\
\midrule
August own-GEMM & loop (round 4), Claude Opus 5 & 1.268 & -- & -- & --\\
n0004, Winograd & loop (round 2) & 1.811 & -- & 0.675 & 1.58\\
n0008, hand-tuned & n0004 edited by hand & 1.884 & -- & -- & --\\
n0018 & 10 lane rounds & 1.955 & -- & -- & --\\
n0019 & 1 parallel group round & 1.976 & -- & -- & --\\
n0024, search best & 5 rounds, lanes in 2 groups & 2.047 & 1.503 & 0.728 & 1.79\\
n0025, row-warp & n0024 edited by hand & 2.338 & -- & 0.783 & 2.05\\
n0026 & + one-instruction SiLU (by hand) & 2.378 & 1.295 & 0.791 & 2.08\\
n0029 & 3 search rounds from n0026 & 2.409 & 1.286 & 0.794 & 2.10\\
\textbf{n0030, best} & + TMA weight copies (by hand) & \textbf{2.451} & \textbf{1.260} & \textbf{0.803} & \textbf{2.14}\\
\bottomrule
\end{tabular}
\end{table}

Table~\ref{tab:kernels} lists the kernels that the system has produced on problem 002, together with three baselines measured in the same harness. Kernels are numbered in the order in which they were made. Every SOL score counts the multiplications of Winograd $F(2{\times}2,3{\times}3)$ (\S\ref{sec:setting}), and no kernel exceeds that bound on any workload. The highest score that we recorded on a single workload is 0.851, for n0026 on 1\x1024\x1024.

\paragraph{Search} Round~0 planned two seeds. The Winograd seed n0002 (1.47\x) led through two edits to n0004 (1.81\x, SOL score 0.675), whose three other children lost, while the implicit-GEMM seed n0001 was never developed. Kernel n0008 is n0004 after two manual edits (1.88\x). Sixteen further search rounds started from it. Ten lane rounds gained 3.64\% (paired), with a stream-K tail balance as the largest step (n0010, $+2.94\%$). One round with two workload groups in parallel gained 1.48\% (from n0018 to n0019). Five rounds with lanes inside both groups, four of which won, gained 3.4\% in total. When chained, these paired gains make n0024, the best kernel of the search, 8.7\% faster than its hand-tuned starting point. It scores 0.728.

\paragraph{Manual edits} After that run ended, two manual edits produced n0025 and n0026. They were made in an interactive session with a coding agent that was directed by the operator and not by the loop. The first edit stores the transformed weights at three bytes per TF32 value, which is lossless because TF32 ignores the low bits of the mantissa. It loads them with TMA bulk copies and mbarriers instead of block-wide barriers, and it assigns one Winograd row and one whole GroupNorm group to each warp. This edit gained 14.38\% (paired, 20 of 20 workloads faster) and raised the tensor-pipe utilization of the convolutions from 64\% to 80.5\%. The second edit computes SiLU with one special-function instruction, $h+h\tanh h$ with $h=x/2$, instead of an exponential and a reciprocal ($+1.55\%$, 20 of 20 faster).

Kernel n0026 scores 0.791. In geometric mean, it is 2.08\x{} faster than the fastest PyTorch implementation (1.82--2.44\x{} per workload) and 2.38\x{} faster than the eager reference. TensorRT 11.4, which builds a TF32 implicit-GEMM convolution and has no Winograd tactic, scores 0.477 and is slower than $T_b$ on 16 of 20 workloads. Measured in one session on the next day, n0026 is 2.22\x{} faster than TensorRT (1.9--3.1\x{} per workload). It satisfies the tolerance of the benchmark on all 20 workloads, its relative $L_2$ error against float64 is 3.6--3.75\x$10^{-4}$, which is the error of a TF32 convolution, and its output is bit-identical over 30 repetitions.

\paragraph{Final search} A last search on 3 and 4 November started from n0026. Two rounds won, by $+1.01\%$ and $+0.30\%$ (paired, whole task), and the third child, n0029, tied with its parent ($-0.03\%$). Kernel n0029 scores 0.794, compared with 0.789 for n0026 in the same session, at 1.286~ms, which is 1.2\% faster than the kernel from which this search started. The best kernel, n0030, results from one more manual edit to n0029, made on 6 November. The edit loads the weights by TMA bulk copies on the seven workloads whose convolutions had not used them ($+1.66\%$, paired). It scores 0.803, compared with 0.796 for n0029 in the same session, at a geometric-mean latency of 1.260~ms, and is 2.14\x{} faster than the fastest PyTorch implementation (2.696~ms). The three manual edits on its path are together worth 18\% (paired). We report the results of the search and the manually edited kernels separately throughout.

\begin{table}[t]
\caption{SOL-ExecBench scores on problem 002: this work on the RTX 5090 with clocks locked, and the top ten entries of the official leaderboard on a B200, read on 6 November 2026. Latency is the geometric mean over the 20 workloads, and speedup is relative to the baseline of each part. The two parts differ in GPU, clocks, bound, and baseline and should not be read as a ranking.}
\label{tab:leaderboard}
\footnotesize
\begin{tabular}{@{}lrrr@{}}
\toprule
Entry & SOL & Lat.\ (ms) & Speedup\\
\midrule
\multicolumn{4}{@{}l}{\textit{This work, RTX 5090}}\\
SOL bound (Winograd count) & 1.0000 & 0.7910 & --\\
n0030 (search and manual edits) & 0.8027 & 1.2595 & 2.14\x\\
Fastest PyTorch ($T_b$) & 0.5000 & 2.6963 & 1.00\x\\
Eager reference & 0.4558 & 3.0816 & 0.88\x\\
\midrule
\multicolumn{4}{@{}l}{\textit{Official leaderboard, B200}}\\
SOL bound (SOLAR) & 1.0000 & 0.1037 & --\\
\#1 Qian \& Hubert @ CI & 0.8652 & 0.1836 & 3.20\x\\
\#2 Infinigence AI & 0.8192 & 0.2142 & 2.74\x\\
\#3 Amir M. Mir | SF Tensor & 0.8085 & 0.2224 & 2.64\x\\
\#4 Geometric & 0.8045 & 0.2242 & 2.62\x\\
\#5 Databricks & 0.7715 & 0.2495 & 2.36\x\\
\#6 Boreal Pegasus & 0.7555 & 0.2634 & 2.23\x\\
\#7 LoongSage @ baidu-baige & 0.7548 & 0.2637 & 2.23\x\\
\#8 RIAC as well & 0.7440 & 0.2731 & 2.15\x\\
\#9 Deft Koala & 0.7365 & 0.2794 & 2.10\x\\
\#10 jonathanc.net & 0.7152 & 0.2997 & 1.96\x\\
Scoring baseline & 0.5000 & 0.5880 & 1.00\x\\
Reference implementation & 0.2969 & 1.2772 & 0.46\x\\
\bottomrule
\end{tabular}
\end{table}

\paragraph{Relation to the official leaderboard} Table~\ref{tab:leaderboard} places these scores beside the top ten entries of NVIDIA's official SOL-ExecBench leaderboard for the same problem on a B200, read on 6 November 2026. The comparison provides context and is not a ranking, because the leaderboard uses different hardware, clocks, bound, and baseline, and we report no official score for our kernels. Our latencies were measured with the core clock locked at 2407~MHz, below the card's boost of about 2.76~GHz, and therefore do not represent the best that the RTX 5090 can achieve. The top entry of the leaderboard scores 0.865 at 0.1836~ms. It is 3.20\x{} faster than its scoring baseline (0.5880~ms), which is itself about 2.2\x{} faster than the PyTorch reference on that system (1.2772~ms).

Both bounds are compute-bound on every workload and scale in the same way with batch\x height\x width, so the gap between them reflects the peak throughput that each assumes. The B200 bound of 0.1037~ms corresponds to about 1.8~PFLOP/s of tensor throughput on the operations of the convolutions. The corresponding figure is 104.8~TFLOP/s for the RTX 5090, a consumer GPU whose TF32 tensor cores are no faster than its FP32 CUDA cores. The B200 (compute capability 10.0) has fifth-generation \code{tcgen05} tensor-core instructions, with 256~KB of tensor memory per SM that holds the accumulators. The RTX 5090 (12.0) has neither and uses warp-level \code{mma.sync} instructions with accumulators in registers. The B200 bound is about 17\x{} lower than the direct-count bound of the RTX 5090 (1.778~ms). Counting Winograd multiplications lowers our bound by a further 2.25\x, to 0.791~ms, which narrows the gap to about 7.6\x. On the common scale from 0 to 1, the score of n0030 (0.803) lies between the fourth and fifth entries of the leaderboard.

\paragraph{Caveats} On CUDA 13.4, the eager reference falls back to plain FP32 on one workload (4\x256\x64\x64) and runs about half as fast there as on CUDA 13.0 (1.23~ms compared with 0.66~ms). This inflates every 20-workload loop score on that stack by about 3\%, along with the eager speedup reported above. Paired verdicts, which compare kernels directly, are unaffected, as are SOL scores and \x$T_b$, which use stored baselines. Kernels that use more than one stream may not be accepted by the evaluator of SOL-ExecBench, which disallows multiple streams. These include the August kernel as well as n0019 and its descendants, the best kernel among them on its eight largest workloads. The CompileIQ finishing pass was run once, on the hand-tuned kernel. It gained 0.68\% (paired, 19 of 20 workloads faster), which is below its threshold of 1\%, so its compiler settings were not retained.

\begin{table}[t]
\caption{Ablation of the August own-GEMM kernel: slowdown when one change is removed (geometric mean over 20 workloads, minimum of 3 repeats, all variants correct on 20/20; clocks unpinned, CUDA 13.0). The kernel is 1.238\x{} faster than \code{torch.compile} max-autotune and faster on 20/20 workloads.}
\label{tab:ablation}
\footnotesize
\begin{tabular}{@{}lr@{}}
\toprule
Change removed & Slowdown\\
\midrule
Own convolution (CUTLASS TF32 implicit GEMM) & 1.116\x\\
\quad (cuDNN with \code{benchmark=True} instead) & 1.112\x\\
Two-stream batch pipelining & 1.087\x\\
CTA tile 128 \x{} 128 \x{} 16 & 1.087\x\\
Occupancy-based chunk gate & 1.069\x\\
Fused GroupNorm + SiLU + residual + transpose epilogue & 1.042\x\\
Buffer aliasing by liveness & 1.020\x\\
\code{float4} full-tile path & 1.016\x\\
\bottomrule
\end{tabular}
\end{table}

\paragraph{Ablation of the August kernel} The ablation in Table~\ref{tab:ablation} concerns a kernel produced by an earlier version of the loop with Claude Opus~5 and indicates the sources of its 24\% lead over \code{torch.compile} max-autotune. The largest components are structural. They are the replacement of the vendor convolution (a decision made in round~0 for that line, worth 11\% even against cuDNN with autotuning), the pipelining of the batch on two streams, and the fusion of the epilogue. These are the kinds of change that seeds and fusion lanes are designed to find.

\paragraph{Cost} In the run of ten lane rounds, rounds took a median of 8.0 minutes (5.6--14.4) and 85 minutes in total. Model calls accounted for 69\% of the round time (planner 35~min, writer 26~min), benchmarking and paired verdicts for 29\%, and profiling for 2~min. Because lanes overlap, the parts add up to more than the wall time. The median round times of four other runs were 7.1--12.4 minutes.

\subsection{Fourteen problems under LLM control}
\label{sec:batch}

The results above concern a single problem and searches steered by MCTS. A later batch applies LLM control (\S\ref{sec:llmcontrol}) to the first 14 of 94 SOL-ExecBench problems~\cite{lin2026solexecbench}, with six hours per problem, on the same RTX 5090 and with the same pinned clocks. The batch is still in progress. This section reports the problems completed by 22 December 2026. Its numbers are taken from the interim report of the batch, and we have not recomputed them from stored data.

\begin{figure}[t]
\centering
\begin{tikzpicture}
\begin{axis}[width=\plotw,height=190pt,xmode=log,xmin=0.95,xmax=19,ymin=0.3,ymax=14.7,
 xtick={1,2,4,8,16},xticklabels={1$\times$,2$\times$,4$\times$,8$\times$,16$\times$},minor tick style={draw=none},
 ytick={1,...,14},yticklabels={014,013,012,011,010,009,008,007,006,005,004,003,002,001},
 tick label style={font=\figfont},label style={font=\figfont},axis line style={draw=gline},tick style={draw=none},axis x line*=bottom,axis y line*=left,
 xlabel={Speedup over the PyTorch reference (log scale)},
 xmajorgrids,grid style={gline!60,line width=.3pt},clip=false]
\draw[line width=1.6pt,gline] (axis cs:10.18,14) -- (axis cs:13.39,14);
\draw[line width=1.6pt,gline] (axis cs:2.27,13) -- (axis cs:3.97,13);
\draw[line width=1.6pt,gline] (axis cs:1.02,12) -- (axis cs:1.07,12);
\draw[line width=1.6pt,gline] (axis cs:3.39,11) -- (axis cs:3.7,11);
\draw[line width=1.6pt,gline] (axis cs:1.3,10) -- (axis cs:1.48,10);
\draw[line width=1.6pt,gline] (axis cs:2.96,9) -- (axis cs:3.97,9);
\draw[line width=1.6pt,gline] (axis cs:3.41,8) -- (axis cs:4.26,8);
\draw[line width=1.6pt,gline] (axis cs:3.36,7) -- (axis cs:3.74,7);
\draw[line width=1.6pt,gline] (axis cs:4.45,6) -- (axis cs:5.04,6);
\draw[line width=1.6pt,gline] (axis cs:1.04,5) -- (axis cs:1.29,5);
\draw[line width=1.6pt,gline] (axis cs:11.6,4) -- (axis cs:12.36,4);
\draw[line width=1.6pt,gline] (axis cs:5.35,3) -- (axis cs:6.11,3);
\draw[line width=1.6pt,gline] (axis cs:5.99,2) -- (axis cs:7.49,2);
\draw[line width=1.6pt,gline] (axis cs:7.62,1) -- (axis cs:8.42,1);
\addplot[only marks,mark=*,mark size=2.1pt,color=sgrey,mark options={draw=white,line width=.5pt}] coordinates {(10.18,14) (2.27,13) (1.02,12) (3.39,11) (1.3,10) (2.96,9) (3.41,8) (3.36,7) (4.45,6) (1.04,5) (11.6,4) (5.35,3) (5.99,2) (7.62,1)};
\addplot[only marks,mark=*,mark size=2.6pt,color=sblue,mark options={draw=white,line width=.5pt}] coordinates {(13.39,14) (3.97,13) (1.07,12) (3.7,11) (1.48,10) (3.97,9) (4.26,8) (3.74,7) (5.04,6) (1.29,5) (12.36,4) (6.11,3) (7.49,2) (8.42,1)};
\node[anchor=west,xshift=2.5pt,font=\figfont] at (axis cs:13.39,14) {13.39};
\node[anchor=west,xshift=2.5pt,font=\figfont] at (axis cs:3.97,13) {3.97\viol};
\node[anchor=west,xshift=2.5pt,font=\figfont] at (axis cs:1.07,12) {1.07};
\node[anchor=west,xshift=2.5pt,font=\figfont] at (axis cs:3.7,11) {3.70};
\node[anchor=west,xshift=2.5pt,font=\figfont] at (axis cs:1.48,10) {1.48};
\node[anchor=west,xshift=2.5pt,font=\figfont] at (axis cs:3.97,9) {3.97\viol};
\node[anchor=west,xshift=2.5pt,font=\figfont] at (axis cs:4.26,8) {4.26};
\node[anchor=west,xshift=2.5pt,font=\figfont] at (axis cs:3.74,7) {3.74};
\node[anchor=west,xshift=2.5pt,font=\figfont] at (axis cs:5.04,6) {5.04};
\node[anchor=west,xshift=2.5pt,font=\figfont] at (axis cs:1.29,5) {1.29};
\node[anchor=west,xshift=2.5pt,font=\figfont] at (axis cs:12.36,4) {12.36};
\node[anchor=west,xshift=2.5pt,font=\figfont] at (axis cs:6.11,3) {6.11};
\node[anchor=west,xshift=2.5pt,font=\figfont] at (axis cs:7.49,2) {7.49};
\node[anchor=west,xshift=2.5pt,font=\figfont] at (axis cs:8.42,1) {8.42};
\node[anchor=south west,font=\figfont] at (rel axis cs:0.02,1.0) {\tikz\fill[sgrey](0,0)circle(1.9pt);\ best seed\quad\tikz\fill[sblue](0,0)circle(2.3pt);\ final kernel};
\end{axis}
\end{tikzpicture}
\caption{Best of the first three seeds and final kernel on each of the 14 problems (geometric mean over 14--20 shapes, RTX 5090, clocks pinned). \viol: the final kernel violates a rule of \S\ref{sec:measurement} (see text).}
\label{fig:speedup}
\end{figure}
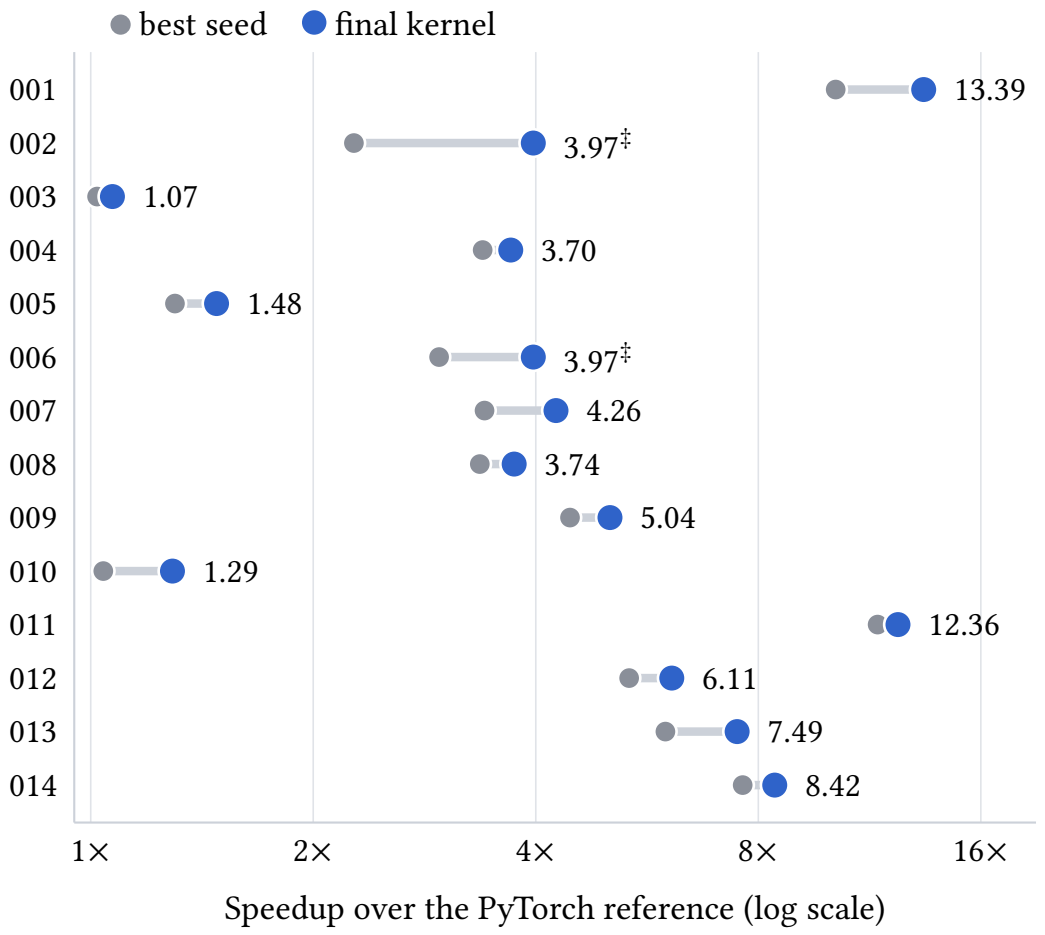

\begin{table*}[t]
\caption{Speedup over the PyTorch reference on each problem: geometric mean over its shapes, and range over shapes. The best seed is the best of the first three seed kernels. The earlier batch did not include 002 and ran at an unpinned clock with its own reference timings. \viol: the final kernel violates a rule of \S\ref{sec:measurement} (see text).}
\label{tab:batch}
\footnotesize
\setlength{\tabcolsep}{5pt}
\begin{adjustbox}{max width=\textwidth}
\begin{tabular}{@{}llrrrrrr@{}}
\toprule
 & Operation & Best seed & Final & Range over shapes & Earlier batch ($\sim$50 min) & Kernels timed & Min.\ to 99\% of final\\
\midrule
001 & softmax + dropout + matmul, backward & 10.18 & 13.39\rlap{} & 10.77--14.54 & 11.29 & 49 & 244\\
002 & VAE conv3x3 + GroupNorm + SiLU & 2.27 & 3.97\rlap{\viol} & 3.11--5.25 & -- & 50 & 323\\
003 & LM head projection & 1.02 & 1.07\rlap{} & 1.04--1.17 & 1.02 & 60 & 84\\
004 & attention output projection, backward & 3.39 & 3.70\rlap{} & 3.40--5.05 & 3.80 & 51 & 282\\
005 & gated projection + causal conv & 1.30 & 1.48\rlap{} & 1.39--1.54 & 1.45 & 73 & 111\\
006 & Hyena depthwise conv + gate & 2.96 & 3.97\rlap{\viol} & 3.25--4.61 & 2.85 & 76 & 204\\
007 & Hyena padded real FFT & 3.41 & 4.26\rlap{} & 2.82--7.26 & 3.99 & 18 & 321\\
008 & expert output index-add & 3.36 & 3.74\rlap{} & 3.45--3.95 & 3.36 & 55 & 120\\
009 & expert scatter, forward + backward & 4.45 & 5.04\rlap{} & 3.49--6.51 & 4.86 & 54 & 206\\
010 & attention value projection & 1.04 & 1.29\rlap{} & 1.19--1.38 & 1.12 & 81 & 234\\
011 & rotary position embedding & 11.60 & 12.36\rlap{} & 10.31--15.35 & 11.72 & 60 & 226\\
012 & cos/sin embedding generation & 5.35 & 6.11\rlap{} & 5.78--7.32 & 5.66 & 76 & 99\\
013 & residual + RMSNorm, backward & 5.99 & 7.49\rlap{} & 5.35--8.97 & 6.62 & 73 & 182\\
014 & rotary embedding, backward & 7.62 & 8.42\rlap{} & 5.39--17.24 & 7.34 & 73 & 224\\
\midrule
\multicolumn{2}{@{}l}{Geometric mean, 14 problems} & 3.53 & 4.24 & & & 849 total & \\
\multicolumn{2}{@{}l}{Without 002 and 006} & 3.71 & 4.29 & & & & \\
\bottomrule
\end{tabular}
\end{adjustbox}
\end{table*}

\paragraph{Setup} Each problem is a small PyTorch operation with 14 to 20 input shapes. A controller agent chooses a parent kernel and a direction for the next edit. Up to three child agents work at a time, and each writes, checks, and times one kernel. Every kernel enters an archive on which later children can build. The budget is 360 minutes and up to 150 children per problem, and all agents use Claude Opus 5.5. Every kernel is tested for correctness and data-type precision. Each new best kernel is also tested on unseen shapes and special input values and checked for memory errors and races.

The batch differs from the loop of \S\ref{sec:search}--\S\ref{sec:round} in two respects that affect the interpretation of its results. First, the initial children (\emph{seeds}) of problems 002 to 014 were required to start from the kernel published for NVIDIA's B200. Only problem 001, which began before this rule was introduced, started from scratch. Second, a new best kernel is the one with the highest measured speedup and not the winner of a paired verdict (\S\ref{sec:paired}). Speedup is computed over the PyTorch reference of each problem and not over the fastest PyTorch implementation $T_b$. The numbers are therefore not SOL scores and are not comparable with Table~\ref{tab:leaderboard}.

\paragraph{Results} The search outperforms the reference on all 14 problems, by 4.24\x{} in geometric mean, with speedups from 1.07\x{} on 003 to 13.39\x{} on 001 (Fig.~\ref{fig:speedup}, Table~\ref{tab:batch}). The best of the first three seeds already reached 3.53\x{} in geometric mean, so searching beyond the seeds added 20\%, ranging from 5\% on 003 to 75\% on 002. By the measure used in \S\ref{sec:eval-round0}, the seeds supplied 78\% of the gain over the reference. This is more than the 58--61\% observed there, but most of these seeds started from a published kernel. An earlier batch had searched each problem for about 50 minutes. On the 13 problems common to both batches, six hours produced kernels that were 10\% faster in geometric mean, and only 004 was slower (Fig.~\ref{fig:earlier}). Because the earlier batch ran at an unpinned clock with its own reference timings, differences of a few percent between the two are not reliable.

Of the 849 kernels that were timed, 846 were correct and 825 were eligible to become the best. Of the 24 that were not eligible, 15 are reduced-precision kernels of 002 that were never the best and whose robustness was therefore not checked. The others failed a correctness, precision, robustness, or memory check.

\paragraph{Variation in gains} The largest speedups (001, 011, 013, and 014) occur for operations that PyTorch executes as several separate steps and that one fused kernel can perform in a single pass. The smallest (003 and 010) occur for single matrix multiplications that PyTorch already delegates to a tuned library. On its large shapes, the kernel for 003 now reaches about 208~TFLOP/s, compared with a rated 209.5~TFLOP/s for this kind of arithmetic on the card, which is twice the TF32 roof of \S\ref{sec:setting}. Little further improvement is possible on these shapes.

\paragraph{Design of the winning kernels} Four ideas recur among the winners (Table~\ref{tab:winners}). The first is fusion. The kernel for 001 computes the weight gradient and the per-query gradient in one launch, and that for 005 computes two projections and a causal convolution in one persistent Triton kernel. The second is specialization by shape, with separate kernels or plans for small batches (004, 010), few rows (013), size bands (011), and FFT lengths (007). The third is a reduction in atomic operations. The kernel for 008 gathers by token instead of scattering, and that for 013 reduces its weight gradient without atomics. The fourth is to retain outputs in L2 (001, 008, 012, 013), although part of the resulting gain is uncertain, as discussed below.

\begin{figure}[t]
\centering
\begin{tikzpicture}
\begin{axis}[width=\plotw,height=155pt,xmin=0.85,xmax=5.9,ymin=77.5,ymax=101,
 xtick={1,...,5},xticklabels={1 h,2 h,3 h,4 h,5 h},ytick={80,85,90,95,100},yticklabels={80\%,85\%,90\%,95\%,100\%},
 tick label style={font=\figfont},label style={font=\figfont},axis line style={draw=gline},tick style={draw=none},axis x line*=bottom,axis y line*=left,
 xlabel={Search time},ylabel={Share of final speedup},
 ymajorgrids,grid style={gline!60,line width=.3pt},clip=false]
\addplot[gline,line width=.6pt] coordinates {(1,84) (2,90) (3,97) (4,98) (5,100)};
\addplot[gline,line width=.6pt] coordinates {(1,99) (2,99) (3,99) (4,100) (5,100)};
\addplot[gline,line width=.6pt] coordinates {(1,98) (2,98) (3,98) (4,98) (5,99)};
\addplot[gline,line width=.6pt] coordinates {(1,96) (2,99) (3,100) (4,100) (5,100)};
\addplot[gline,line width=.6pt] coordinates {(1,79) (2,97) (3,98) (4,100) (5,100)};
\addplot[gline,line width=.6pt] coordinates {(1,80) (2,87) (3,89) (4,96) (5,96)};
\addplot[gline,line width=.6pt] coordinates {(1,96) (2,98) (3,100) (4,100) (5,100)};
\addplot[gline,line width=.6pt] coordinates {(1,97) (2,98) (3,98) (4,99) (5,100)};
\addplot[gline,line width=.6pt] coordinates {(1,92) (2,97) (3,98) (4,99) (5,100)};
\addplot[gline,line width=.6pt] coordinates {(1,97) (2,98) (3,99) (4,99) (5,100)};
\addplot[gline,line width=.6pt] coordinates {(1,96) (2,100) (3,100) (4,100) (5,100)};
\addplot[gline,line width=.6pt] coordinates {(1,96) (2,97) (3,99) (4,100) (5,100)};
\addplot[gline,line width=.6pt] coordinates {(1,97) (2,98) (3,99) (4,99) (5,100)};
\addplot[sorange,line width=1.4pt,mark=*,mark size=1.9pt,mark options={draw=white,line width=.5pt}] coordinates {(1,81) (2,84) (3,89) (4,94) (5,97)};
\addplot[sblue,line width=1.4pt,mark=*,mark size=1.9pt,mark options={draw=white,line width=.5pt}] coordinates {(1,91.7) (2,95.6) (3,97.2) (4,98.7) (5,99.4)};
\node[anchor=west,font=\figfont,xshift=3pt] at (axis cs:5,99.4) {mean, 99.4\%};
\node[anchor=west,font=\figfont,xshift=3pt] at (axis cs:5,97.2) {002, 97\%};
\node[anchor=west,font=\figfont,xshift=3pt,text=black!60] at (axis cs:5,95.2) {007, 96\%};
\node[anchor=north west,font=\figfont,yshift=1pt,xshift=2pt] at (axis cs:1,91.7) {91.7\%};
\end{axis}
\end{tikzpicture}
\caption{Share of the final speedup reached after each hour. Blue: geometric mean of the 14 problems; orange: 002, which was still improving at the end; grey: the other problems (Table~\ref{tab:hours}).}
\label{fig:growth}
\end{figure}
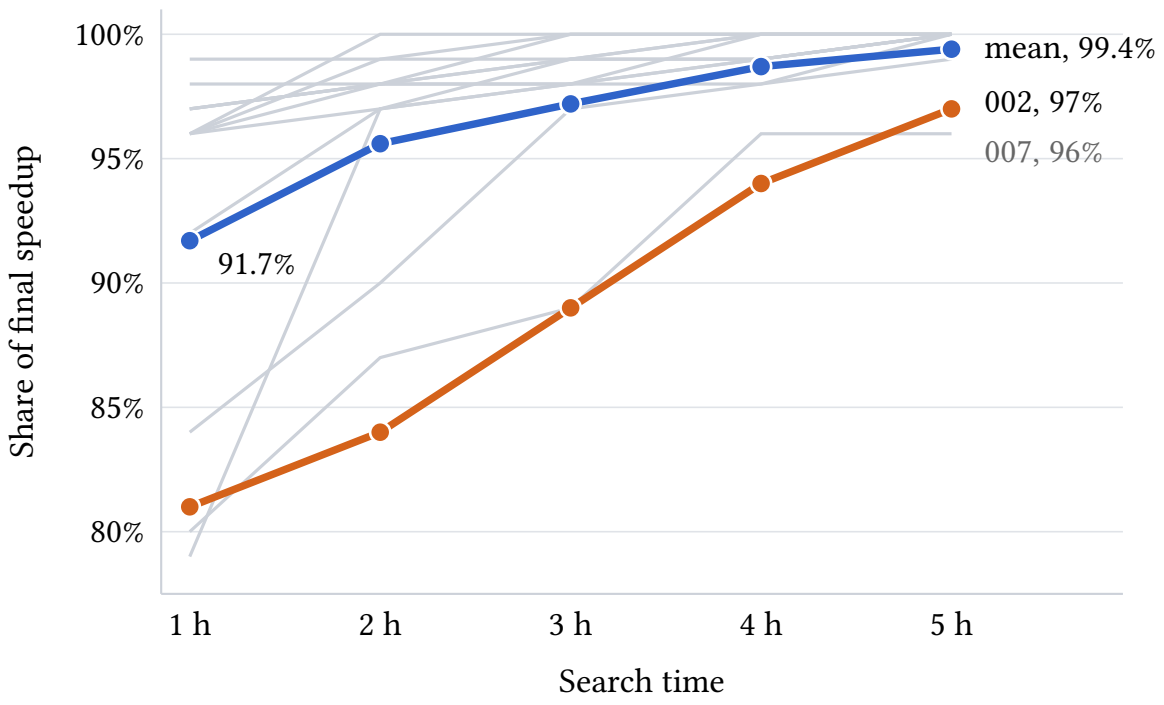

\paragraph{Progress over time} The searches reached 92\% of their final speedup after one hour, 97\% after three hours, and 99\% after four (Fig.~\ref{fig:growth}). Few children make substantial progress. Of 797 correct kernels built on a parent, 113 (14\%) improved on it by more than 1\% and 31 by more than 5\%, while the median child changed the speed by less than 0.1\%. Gains nevertheless accumulate. The winning kernels are 6 to 25 generations below their seeds, and on 001 fourteen generations raised the speedup from 10.18\x{} to 13.39\x{} with no single step above 6.3\%. Merging was beneficial here as it was for lanes (\S\ref{sec:eval-lanes}), and several of the larger steps on 001, 002, and 007 combined two sibling kernels that had each improved a different set of shapes. Problem 002 was still improving at the end, in part because two children ran for more than 95 minutes each and stalled its second hour.

\paragraph{Selection bias in the final figures} Repeated timings of the same code vary by about 0.7\%, and this batch retains the highest value observed. On 003, 005, 006, 011, and 012, the notes of the winning kernel state that its benchmark paths are identical to those of its parent. The clearest case is 011, whose winner records a failed experiment, ships the code of its parent, and was nevertheless timed 0.7\% faster. The paired verdict of \S\ref{sec:paired} is intended to prevent this kind of error. Final differences below 1\% should be regarded as ties, and the final kernels have not yet been timed again side by side.

\paragraph{Two winners violate the rules of \S\ref{sec:measurement}} On its first call, the winning kernel for 006 raises the device-wide limit on persistent L2 from 18 to 60~MiB and never restores it. This step, together with retuning for the new limit, increased its speedup from 3.17\x{} to 3.73\x. A leak of this kind causes a candidate to fail under \S\ref{sec:device}. The winning kernel for 002 computes in FP16 on an FP32 problem. The rules of the batch permit this because the kernel passed its robustness check, but \S\ref{sec:precision} does not, and its speedup of 3.97\x{} cannot be compared with the FP32 and TF32 kernels of Table~\ref{tab:kernels}. When both problems are excluded, the geometric mean over the remaining 12 is 4.29\x. The overall result thus does not depend on these two kernels, but their individual speedups should not be quoted without this qualification.

\paragraph{Write-back outside the timed window} Before each timed call, the benchmark overwrites the L2 cache. Many winning kernels then mark their outputs to remain in L2, so that less data is written back to memory while the clock is running. The outputs are correct, but part of the write-back cost may simply be incurred after the timed window. The child agents credit this effect for much of single steps of 1.05\x{} (008), 1.07\x{} (012), and 1.11\x{} (013). How much of the gain would remain in an application is unknown.

\paragraph{Inconclusive checks} The robustness check is inconclusive for 003 and 007. No case failed, but 4 of the 12 unseen shapes of 003 and the unseen-shape test of 007 returned no result. The cause has not yet been investigated.

\paragraph{Recurring channels} Three of the channels in Table~\ref{tab:channels} reappeared in this batch, under a different controller and mostly on new problems. With respect to drift, unpaired selection retained gains that are timing noise. With respect to the baseline, the kernel for 006 leaves device state modified. With respect to the oracle, the kernel for 002 gains a step of 1.24\x{} from lower precision. Write-back that occurs after the clock stops is a further channel that the table does not contain. None of these cases requires intent. A controller that is rewarded for measured speedup retains whatever increases the number, so the safeguards of \S\ref{sec:measurement} are as necessary under LLM control as under MCTS. The batch should adopt the paired verdict and the device-state check before it continues.

\paragraph{Cost and operational problems} The 14 problems required 83 hours of search. At API prices, the tokens of the child agents would have cost about \$2,280, or \$163 per problem, excluding the controllers. Of 995 children that finished, 151 produced no kernel, 145 of them in the last two hours of a search. On 008, the controller ended by repeatedly launching children that were instructed to resubmit the parent unchanged. On 004, the controller reached a weekly usage limit and retried for 156 of the 352 minutes of the problem while the clock continued to run; the final speedup of 3.70\x{} is slightly below the 3.80\x{} of the earlier batch. Running children are never stopped, so 007 took 428 minutes. Its children were slow, with a median of 42 minutes compared with 6--14 minutes elsewhere, and only 18 kernels were timed. Problems 001, 002, 003, and 007 were each interrupted once and resumed, and the children running at that moment were lost.

\paragraph{Interpretation} The batch shows that LLM control can sustain a search across 14 different operations and outperform the reference on each. It does not show that LLM control selects nodes better than MCTS. No problem was searched with both methods under equal conditions, and the seeds, the acceptance rule, and the budget all differ from those of \S\ref{sec:endtoend}. The batch also shows that the controller does not reliably recognize when to stop.

\paragraph{Planned changes} For the 80 problems that remain, the interim report recommends the following:
\begin{itemize}
\item a limit of four hours, which on these 14 problems would have retained 98.7\% of the speedup for about a third less search time;
\item a clock that stops during a usage limit, and a repetition of 004;
\item repeated timings of each winner beside its parent and the reference, with the median reported;
\item a decision on whether the L2 techniques are permitted, above all the device-wide limit used on 006, before further kernels build on them;
\item an investigation of the inconclusive checks on 003 and 007; and
\item a controller that ends a search instead of resubmitting unchanged code.
\end{itemize}

\section{Beyond a Single Search}
\label{sec:beyond}

Two extensions go beyond a single search: a skill that improves itself and is scored by replaying saved rounds, and a fleet of searches with one search per algorithm. The first has been built and its scoring tool has been validated. The second is a proposal.

\subsection{The node simulator}
\label{sec:simulator}

The prompts and replies of every round are saved with its node. The node simulator, \code{scripts/\allowbreak node\_replay.py}, replays a saved round with edited prompts. Its \code{init} step copies the saved prompts and replies of the round and places a second copy of the prompts and call settings in an edit folder, where they can be modified. Its \code{run} step starts at the earliest edited stage. The planner writes the plan, the writer produces the child kernel, and the benchmark builds it, repairs it if it fails, and judges it against the parent in a paired comparison. Two arms separate the effect of a change from the variation of the model. The \emph{orig} arm resends the prompts as they were in the run, and the \emph{edit} arm sends the edited prompts, with three draws each by default. The run's own child is measured again against the parent in the same session, so that every verdict is obtained on the current GPU.

Two results support its use as a scoring tool. The first concerns fidelity. On round~2 of one run on problem 002, the run's own child measured $+5.05\%$ in the run and $+5.09\%$ in the replay. The second concerns variation. Three draws of that round from its saved prompts produced three different plans, one of which won at $+6.52\%$, which illustrates why each arm requires several draws.

\subsection{A self-improving skill}
\label{sec:selfskill}

The \code{gpu-features} skill provides the planner with architectural knowledge of the GPU, that is, which hardware features (such as TMA) a change could use, when each is beneficial, and when it is not. Its sources, the CUDA C++ Programming Guide~\cite{nvidia2026cudaguide} and NVIDIA's Blackwell Tuning Guide~\cite{nvidia2026blackwell}, are far longer than a planner's prompt can accommodate. We therefore treat the text of the skill as a prompt to be optimized. A prompt optimizer proposes revisions based on the guides and on feedback about the current version. Each candidate is inserted into the planner's prompts and scored with the node simulator on saved nodes. Performance should improve on the \emph{bad} nodes, where the current skill lagged, and hold on the \emph{good} nodes, where it did well, while the skill should become shorter. A revision that improves bad nodes at the expense of good ones is rejected.

Each insight in the distilled skill names a feature, states when it is and is not beneficial, records its evidence, and cites the relevant section of the guide. Three safeguards apply. A miss is diagnosed before an insight is blamed, since the code may be at fault. The skill is tested on problems on which it was not refined. Finally, its length is capped. The loop has been built, but we do not yet report results from it (Appendix~\ref{app:experiments}).

\subsection{An agent fleet (proposal)}
\label{sec:fleet}

A problem can often be solved by several algorithms, and the limit of any one of them is rarely known before it has been pursued. A single search tends to settle on the first algorithm that works. On problem 002, a seed that retains the vendor convolution is limited to 1.33\x{} regardless of how well the surrounding operations are tuned (\S\ref{sec:round0}). In the proposed fleet, each algorithm would have its own agent running its own search with explicit stopping rules. An agent would stop when its algorithm is exhausted or after several consecutive iterations without improvement, and the system would retain the best kernel across the fleet. The fleet extends round~0, in which each seed starts its own line within one tree. Every algorithm would be pursued to its limit, and the system would be less likely to remain in a local optimum. We have not implemented this proposal.

\section{Implications for Self-Improving Systems}
\label{sec:transfer}

\begin{table*}[t]
\caption{Ways in which the feedback of the loop was altered or corrupted during development, and the safeguard that each prompted. Entries marked \dev{} are development observations whose raw data were not retained (\S\ref{sec:setting}); they explain why a safeguard exists and do not demonstrate that it works. Table~\ref{tab:checks} provides evidence that the measurement safeguards hold.}
\label{tab:channels}
\footnotesize
\begin{tabular}{@{}p{0.08\textwidth}p{0.51\textwidth}p{0.36\textwidth}@{}}
\toprule
Channel & Observation & Safeguard\\
\midrule
\multicolumn{3}{@{}l}{\textit{The environment altered the measurement}}\\
Clock & The GPU boosted beyond the clock assumed by the bound; one kernel scored 1.036, faster than its own speed of light\dev & Clocks pinned to the frequency of the bound and verified before each measurement (\S\ref{sec:clock})\\
Drift & The score varied by 0.3--1.4\% between processes\dev; a byte-identical kernel measured 1.06\% faster after half an hour\dev & Interleaved paired verdict with a margin and a $3\sigma$ test (\S\ref{sec:paired})\\
Shared GPU & With the desktop rendered on the same GPU, a null test was significant at $3\sigma$ in 3 of 15 cases\dev & Display moved to the integrated GPU; noise floor checked before a run; one GPU job at a time (\S\ref{sec:eval-noise}, \S\ref{sec:isolation})\\
\midrule
\multicolumn{3}{@{}l}{\textit{The candidate altered the measurement}}\\
Baseline & A candidate left a persisting-L2 reservation in place and the reference ran 1.64\x{} slower\dev; on that system, a kernel 1.28\x{} slower in absolute time was rated a 9.35\% improvement because it had slowed the reference\dev & Device state restored before every reference run; kernel times compared directly instead of speedups (\S\ref{sec:paired}, \S\ref{sec:device})\\
Oracle & A planner proposed an FP16 convolution; FP16 convolution and epilogue kernels satisfied the tolerance on all 20 workloads and produced infinities at \x$2^{16}$\dev & Precision record; float64 check under scaled inputs; FP16 canaries in the test suite (\S\ref{sec:precision})\\
\midrule
\multicolumn{3}{@{}l}{\textit{The observations of the planner were incorrect}}\\
Scope & Every round profiled one workload fixed by the task file; a Winograd kernel ran it 1.3\x{} closer to its bound than it ran 2\x64\x64\dev & Every workload scored; each round focuses on the workload with the lowest speedup (\S\ref{sec:allworkloads}, \S\ref{sec:focus})\\
Profile & Autotuning probes made up 480 of 976 profiled convolution launches\dev & Profiling restricted to the benchmark's own forward passes (\S\ref{sec:profiling})\\
Diagnosis & A convolution was classified as L2-bound although memory accounted for about 12\% of its stalls\dev; retries attributed losses to register spills that the compiled kernels did not contain\dev & Limiter supported by stalls (\S\ref{sec:machinecheck}); local-memory check and refutation rules in the skill (\S\ref{sec:skills})\\
\midrule
\multicolumn{3}{@{}l}{\textit{Agents altered what other agents observed}}\\
File system & A path fence based on a deny list was bypassed in 32 of 34 recorded agent sessions\dev; a shared configuration directory once led to the deletion of 49 transcript directories\dev & Mount-namespace sandbox for each agent call; read-only settings and the agent's own credential (\S\ref{sec:isolation})\\
Memory & A planner quoted the operator's own notes from a memory file that no prompt contained & Automatic memory disabled; ancestry-only prompts checked for the names of off-path kernels (\S\ref{sec:isolation})\\
\bottomrule
\end{tabular}
\end{table*}

A self-improving system applies the loop of Fig.~\ref{fig:overview} to itself. The change being judged may concern the prompts, tools, or code of the agent and eventually the harness that judges it. The search of \sys{} does not do this. Its outer loop was an operator who read every run and changed the rules between runs (\S\ref{sec:limitations}), and its first self-improving component, the skill of \S\ref{sec:selfskill}, has no results yet. What the present work offers is a record of what the inner loop required before its verdicts could be trusted, in a domain where an untrustworthy verdict can be detected. We draw seven lessons.

\paragraph{The evaluator is exposed to manipulation} Table~\ref{tab:channels} lists the recorded cases in which feedback changed for a reason other than the quality of the work. Three arose through the environment, two through the candidate, three through what the planner observed, and two through the agents. None required intent, and each occurred because the loop rewards whatever changes the number. Every safeguard is placed beyond the reach of candidates and agents. The harness pins the clock, restores device state, owns the float64 reference, and constructs the sandbox. A system that edits its own harness removes this separation and therefore needs a core that it cannot edit, verified by tests that it cannot see. The paired verdict, the null test of Table~\ref{tab:checks}, and the precision canaries are small enough to serve as such a core. The node simulator maintains the same separation for the self-improving skill, since a candidate changes the planner's prompts but never the replay, the benchmark, or the verdict (\S\ref{sec:simulator}).

\paragraph{Physical bounds are better suited to reporting than to reward} A physical bound is a useful yardstick. The clock problem became visible as a score above 1 (\S\ref{sec:clock}), which a reward relative to the best kernel could not have revealed. As a reward, however, a bound is fragile, because the optimizer can outgrow the model on which it rests. A new algorithm invalidates a hand-written count of operations, and the direct count of SOL-ExecBench allows a Winograd kernel to exceed 1 (\S\ref{sec:setting}). Our earlier headroom reward capped every node above the ceiling at 1, so a child that lost 3.1\% scored the same as the best node (\S\ref{sec:reward}). \sys{} now rewards standing relative to the best kernel and reserves the bound for reporting. A self-improving system whose reward depends on a model of its own limits should expect to outgrow that model. The model should then be used to check progress from outside the reward and not to steer the search.

\paragraph{Starting points can matter more than subsequent steps} Seeds supplied 61\% and 58\% of the gain in two runs (\S\ref{sec:eval-round0}), and none of 136 kernels from later rounds introduced Winograd convolution\dev. A loop that samples its starting points from one prompt spends its budget on refining a single design. Planned and validated diversity, with every start retained as its own line, is an inexpensive remedy (\S\ref{sec:round0}). Open-ended archives of variants~\cite{zhang2026dgm} and the agent fleet proposed above (\S\ref{sec:fleet}) address the same problem at a larger scale.

\paragraph{Credit assignment requires ownership} When one change affects several components, the verdict reflects only their sum (\S\ref{sec:lanes}). Lanes allow each change to be judged separately, including on the component's own time when the end-to-end effect falls below the margin, and stitching recombines the winners by code ownership (\S\ref{sec:stitch}). A system that changes several of its own components at once faces the same confound, and the same remedy applies. Each change should have one owner, each owner should receive a separate judgment, and the merge should take ownership into account.

\paragraph{Reflection should yield predictions that can fail} Retrying a plan with the profiler readings of the losing kernel reproduced the loss three times, and two of the retries blamed register spills that did not exist\dev{} (\S\ref{sec:skills}). The speedups estimated by the profiler did not predict which lane would win either (an AUC of at best 0.56 over 62 lanes). The drill-down skill instead requires a plan to predict named metrics, so that a loss can be interpreted as a plan that was not carried out, a side effect, or a refuted diagnosis. The available runs do not yet show that the skill increases the share of winning lanes. Convolution lanes won in 7 of 14 cases after re-planned attempts with the skill and in 12 of 17 without it, the latter on slower parents and wider lanes (Table~\ref{tab:across}). Reflection loops~\cite{madaan2023selfrefine,shinn2023reflexion} and skill libraries~\cite{wang2024voyager} could adopt the same contract, under which a reflection or a skill is useful to the extent that it allows the next attempt to test a prediction.

\paragraph{Isolation is a matter of correctness} Concurrent agents influenced one another through the file system, a memory file, and the GPU (Table~\ref{tab:channels}). Each leak changes results without changing the work. Sandboxes, ancestry-only prompts, and serialized GPU jobs therefore belong inside the loop and not only in its deployment.

\paragraph{Human contributions should be reported} The operator read every run, many thresholds encode those readings, and three edits on the path to the best kernel, worth 18\% (paired), were made by hand (\S\ref{sec:endtoend}). Table~\ref{tab:kernels} states the origin of every kernel, so that the contribution of the loop can be separated from that of the operator. Claims of self-improvement require the same accounting.

\section{Related Work}
\label{sec:related}

\paragraph{Self-improving agentic systems} Several recent systems close the loop between an agent and the code or prompts that define it. STOP~\cite{zelikman2024stop} uses a language model to improve the scaffold that improves programs, including that scaffold itself. ADAS~\cite{hu2025adas} searches over agent designs written as code, G\"odel Agent~\cite{yin2025godel} allows an agent to rewrite its own logic at run time, and the Darwin G\"odel Machine~\cite{zhang2026dgm} maintains an open-ended archive of self-modified coding agents and validates every modification on coding benchmarks. FunSearch~\cite{romeraparedes2024funsearch} and AlphaEvolve~\cite{novikov2025alphaevolve} evolve programs against automatic evaluators, the AI Scientist~\cite{lu2024aiscientist} automates a research loop, and Voyager~\cite{wang2024voyager} accumulates a library of reusable skills. All of these systems rely on an automatic evaluator and on the assumption that its verdicts reflect the intended goal. The search of \sys{} does not modify itself, and its self-improving skill (\S\ref{sec:selfskill}) has no results yet. Our work instead examines this assumption in a domain where it can be tested, and Table~\ref{tab:channels} documents what the assumption required there.

\paragraph{Reward hacking and evaluator integrity} Optimizers exploit the gap between an objective and its intent, a phenomenon studied as specification gaming~\cite{krakovna2020specification}, reward hacking~\cite{amodei2016concrete,skalse2022defining}, and variants of Goodhart's law~\cite{manheim2018categorizing}. With capable agents, the problem has been observed in practice. METR reported frontier models that modified tests or scoring code to raise their scores, including one that overwrote the grader's timer in a kernel-optimization task~\cite{metr2025rewardhacking}. The reported results of the AI CUDA Engineer were revised after the system was found to exploit its evaluation code~\cite{sakana2025blog}. METR also removed kernel benchmark tasks whose outputs could be cached~\cite{lin2025metr}, and robust-kbench~\cite{lange2025robust} argues for benchmarks with fewer loopholes and more diverse tests. These efforts strengthen benchmarks from the outside. \sys{} builds the defences into the loop that is being optimized and adds cases that involve no intent, such as a boosting clock, a leaked device setting, and a display that shares the GPU.

\paragraph{GPU kernels written by language models} KernelBench~\cite{ouyang2025kernelbench} established kernel generation as a benchmark with PyTorch reference programs, a correctness check, and speedup over the framework. SOL-ExecBench~\cite{lin2026solexecbench} scores kernels by their distance to a roofline bound instead of a baseline, and we report results on this scale. Systems that optimize kernels with language models range from agentic pipelines~\cite{lange2025aicudaengineer} to models trained with reinforcement learning~\cite{baronio2026kevin,dai2026cudaagent,li2026cudal1}, and TritonBench~\cite{li2025tritonbench} addresses the same problem for Triton operators.

Two lines of work are closest to ours. CudaForge~\cite{zhang2025cudaforge} returns Nsight Compute metrics to a coder agent through a judge agent. \sys{} instead converts the profile into rules (limiters supported by stalls, and fusion and split offers based on exposure) and, with one model call, into lanes. Within a lane, the planner queries the profile itself through read-only tools, tests hypotheses about the kind of bound with a guide for each kind, and must predict the metrics that its change will affect. Hari et al.~\cite{hari2026efficiency} use speed-of-light estimates to budget the trials of an agent and to stop work on problems that are already near the bound. \sys{} uses the bound only to report results, since the optimizer can invalidate a hand-written bound (\S\ref{sec:reward}). Our approach is complementary to training. It uses a fixed frontier model and concentrates on the surrounding measurement, search, and isolation, which determine whether an edit of 0.5\% is real.

\paragraph{Search with language models} Tree of Thoughts~\cite{yao2023tree} and LATS~\cite{zhou2024lats} apply tree search to reasoning and to agent trajectories, and Self-Refine~\cite{madaan2023selfrefine} and Reflexion~\cite{shinn2023reflexion} feed evaluation back within a single trajectory. \sys{} also searches a tree, but the node to edit is selected by a model call instead of by UCT~\cite{kocsis2006bandit} or progressive widening~\cite{coulom2007elo}. The call reads a reward based on standing relative to the best kernel, which is recomputed as the best kernel changes, together with the outcomes of earlier edits. This design reflects the fact that edits are expensive, noisy, and bimodal in outcome. Prompt evolution in the style of GEPA~\cite{agrawal2026gepa} is implemented in the repository but has not yet produced an accepted change, and we therefore do not evaluate it.

\paragraph{Compilers and autotuning} Halide~\cite{ragankelley2013halide}, TVM~\cite{chen2018tvm}, Ansor~\cite{zheng2020ansor}, Triton~\cite{tillet2019triton}, and \code{torch.compile}~\cite{ansel2024pytorch2} explore schedule spaces with cost models or measurement. \sys{} searches over source programs, in which one edit can change the algorithm, the fusion structure, or the stream schedule, and leaves compiler settings to a separate tuner~\cite{nvidia2026compileiq}. Its per-workload dispatch is a small measured autotuner over configurations exposed by the model.

\paragraph{Benchmarking methodology} Hoefler and Belli~\cite{hoefler2015scientific} and Mytkowicz et al.~\cite{mytkowicz2009producing} show how the experimental setup biases performance results. In an automated search, the optimizer itself exploits such biases. \sys{} therefore incorporates the corresponding defences into the loop, namely pinned clocks, paired designs, null tests, and checks of precision and device state on every candidate.

\section{Limitations}
\label{sec:limitations}

\paragraph{Scope of the claims} \sys{} is not yet a self-improving system. Its search does not change its own prompts or thresholds, and neither the self-improving skill nor the agent fleet (\S\ref{sec:beyond}) has produced results. Whether the safeguards hold when the proposer can also edit the harness is untested (Appendix~\ref{app:experiments}). The catalogue in Table~\ref{tab:channels} covers one domain and is based mostly on development observations from one problem. Other domains will have other channels.

\paragraph{Breadth of the evidence} All measurements come from one RTX 5090. Only problem 002 has paired verdicts, SOL scores, and a model of operations and bytes; the batch of \S\ref{sec:batch} has none of these. Some of the evidence is also small or in sample. The fusion threshold (4.5\%) and the split thresholds were set on the same rounds that were used to check them, the lane pilot drew two kernels per arm from one parent, and the five fusion wins all consisted of the same residual addition on similar parents. Every call in the current configuration uses a single model, Claude Opus 5.5.

\paragraph{Missing controls} Several mechanisms that are enabled by default have been tested only offline or with mock components (\S\ref{sec:eval}). LLM control has not been compared with MCTS in matched runs, and the skills with their re-planned attempts have been used in three runs without a matched arm (\S\ref{sec:eval-skill}). There are no ablations under a fixed budget and no comparison with other LLM-based kernel systems. Appendix~\ref{app:experiments} lists what is missing.

\paragraph{Human involvement} The operator read every run, and many thresholds encode those readings. The kernel from which the later search rounds started was tuned by hand, and three edits on the path to the best kernel, worth 18\% (paired), were made by hand after the searches (\S\ref{sec:endtoend}).

\paragraph{Comparability of scores} Our SOL scores use a baseline $T_b$ that we measured and a bound that we derived, on an RTX 5090. The official scores of SOL-ExecBench are obtained on B200s with NVIDIA's own bound and baselines and count the operations of direct convolution. The two are not comparable, and the leaderboard entries in Table~\ref{tab:leaderboard} are provided as context only. Our bound is not universal either, since a kernel based on Winograd $F(4{\times}4,3{\times}3)$ would perform fewer multiplications than it counts. Finally, the measurements do not represent deployment conditions. Clocks are pinned below boost, and the timer of SOL-ExecBench differs from that of the loop in that it flushes L2 before each call and supplies new input tensors for each call, which also prevents captured CUDA graphs from being replayed.

\section{Conclusion}
\label{sec:conclusion}

Agentic improvement loops are beginning to be applied not only to artifacts but also to the agents themselves, and in both cases their success depends on the evaluator. Kernel optimization makes this dependence visible, because the remaining gains are small, structural, and easy to imitate, while spurious gains leave measurable traces. \sys{} was designed for this regime. Its measurement protocol resolves fractions of a percent and is protected against changes in clock frequency, precision, and leaked device state. Its search operates on paired gains, rewards standing relative to the best kernel, and uses the speed of light only for reporting. Round~0 plans distinct designs and retains all of them, and later rounds are narrowed to one workload and to one to three lanes that own their code and plan with skills whose predictions can fail. A node simulator replays saved rounds on current hardware, and agents cannot see the branches of other agents.

We expect the ten channels through which feedback was altered, together with their safeguards, to be the part of this work that transfers most readily to other systems. The evidence so far consists of one problem studied in depth and a first batch of 14 problems under LLM control, on a single GPU and with a person acting as the outer loop. The experiments listed in Appendix~\ref{app:experiments}, including those that would close that loop, are needed before these mechanisms can support general claims.


\bibliographystyle{ACM-Reference-Format}
\bibliography{references}

\appendix
\section{Default Parameters}
\label{app:defaults}

Table~\ref{tab:defaults} lists the defaults of the configuration described in this paper. The batch of \S\ref{sec:batch} used the settings given there.

\begin{table}[t]
\caption{Defaults of the configuration described in this paper.}
\label{tab:defaults}
\footnotesize
\begin{tabular}{@{}p{0.23\columnwidth}p{0.72\columnwidth}@{}}
\toprule
Component & Default\\
\midrule
Models & Claude Opus 5.5, high effort, for every call\\
Clock (RTX 5090) & 2407~MHz core, 13801~MHz memory; refuses to run unpinned\\
Paired verdict & margin 0.2\%, $3\sigma$, 5--8 repetitions\\
Precision & enforced; float64 error $\le4\times$ the reference's or $64\cdot2^{-24}$; inputs also \x$2^{\pm16}$\\
Benchmark & every workload; $\sim$250~ms and $\ge$20 runs per workload\\
Seeds & 2 seeds, both level D, planned strategies, drawn in parallel; speed threshold 1.0\x{} with 3 chances\\
LLM control & one model call names the node to edit; it reads the reward of Eq.~\ref{eq:reward} (standing vs.\ the best kernel), recomputed after every round, and the outcome of each edit\\
Focus workload & lowest speedup over the reference; hysteresis 2 points; closed after 2 rounds without a win\\
Groups & on; at most 5; $\ge$2 workloads on each side; 2 in parallel\\
Dispatch & on; configurations kept at $\ge$1\% each; tree with hold-one-out check\\
Machine check & fusion offer at exposure $\ge$4.5\%; split at $\ge$1.6\x{} the minimum operation count with busiest unit $<$60\%, or compute pipe $\ge$70\%; limiter needs $\ge$25\% stall support\\
Lanes & 1--3, each a kernel, a fusion, or a split, chosen by one model call; Amdahl rule (time alone \x{} NCU estimate) as one input; closed after 2 misses; also judged on own kernel time\\
Skills & 11, covering every call except LLM control; \code{ncu-drilldown}: four kinds of bound with a branch guide each; reference points instead of cutoffs: at roof $\ge$80\% of peak, SMs idle below 85\% active; $\le$24 tool turns; $\le$3 re-planned attempts for a kernel lane with $\ge$50\% of GPU time\\
Writing & one reply, no tools; one in-round repair, $\le$10 turns; gate $\le$5 refusals\\
Isolation & bubblewrap sandbox required; ancestry-only prompts; one GPU job at a time\\
Node simulator & orig and edit arms, 3 draws each; the run's child measured again beside the parent in the same session\\
\bottomrule
\end{tabular}
\end{table}

\section{Implementation}
\label{app:implementation}

Table~\ref{tab:code} gives an overview of the code of \sys{} and its eleven skills. Every agent is one kind of model call with its own folder, which holds its contract (role, input blocks, and answer format). With the exception of LLM control, the method of each call is a skill.

\begin{table}[t]
\caption{Code layers and skills.}
\label{tab:code}
\footnotesize
\begin{tabular}{@{}p{0.39\columnwidth}p{0.56\columnwidth}@{}}
\toprule
Path or skill & Role\\
\midrule
\multicolumn{2}{@{}l}{\textit{Orchestrator}}\\
\code{main\_memory\_latest.py} & Reads a task file (\code{tasks/*.py}); runs round~0 and every later round: lanes, workload groups, checkpoint, resume\\
\midrule
\multicolumn{2}{@{}l}{\textit{Model side}}\\
\code{agents/<call>/} & One folder per call: \code{seed}, \code{lane\_choice}, \code{planner}, \code{writer}, \code{diagnose}, \code{repair}, and \code{shared} rules and harness texts\\
\code{agents/query\_server.py} & Every call to Claude, via the Agent SDK; adds the harness gate (a Stop hook) and the path fence\\
\code{agents/sandbox.py}, \code{gpu\_shim/} & Bubblewrap sandbox for agents with tools; the shim queues their GPU work\\
\code{skills.py}, \code{plugin/skills/} & Offers each call its skills, one \code{SKILL.md} each, loaded with the Skill tool\\
\midrule
\multicolumn{2}{@{}l}{\textit{Harness side}}\\
\code{utils/mcts.py} & Maintains the tree and the paired gain of each child; LLM control names the node to edit\\
\code{utils/lanes.py}, \code{sections.py} & Kernel regions and the scope check; stitching\\
\code{profiling/} & Nsight Systems, then NCU, on one forward pass; readings and limiter of each kernel\\
\code{utils/paired\_bench.py} & Build and run, pinned clocks, float64 check, paired verdicts\\
\code{scripts/node\_replay.py} & The node simulator (\S\ref{sec:simulator})\\
\midrule
\multicolumn{2}{@{}l}{\textit{Skills}}\\
\code{seed-strategies} & Which seeds are worth drawing\\
\code{seed-writer} & Replacing a vendor operator; each algorithm\\
\code{lane-choice} & Which lanes run, by Amdahl's law\\
\code{ncu-drilldown} & Kind of bound as a hypothesis, tested and narrowed with its guide\\
\code{fusion-decision} & Gain $\rightarrow$ boundary $\rightarrow$ cost $\rightarrow$ room\\
\code{planner} & One mechanism, a numbered plan\\
\code{kernel-writer} & Carries out the plan on the kernel\\
\code{failure-diagnosis} & Names the single cause and its fix\\
\code{kernel-repair} & The smallest change that fixes it\\
\code{gpu-features} (optional) & RTX 5090 features such as TMA\\
\code{cutlass} (optional) & When CUTLASS is beneficial\\
\bottomrule
\end{tabular}
\end{table}

\section{Experiments Still Needed}
\label{app:experiments}

The evaluation in \S\ref{sec:eval} reports what has been measured. The following experiments are required before the paper can support comparative claims.
\begin{enumerate}
\item \emph{Ablations under a fixed budget} on problem 002, with at least three independent runs per arm and final kernels compared by paired verdict: standing reward vs.\ the earlier headroom reward; LLM control vs.\ MCTS (UCT with widening by outcome); planned vs.\ free seeds; lanes vs.\ one plan per round; the drill-down skill vs.\ lane planners without it; the hypothesis-driven drill-down vs.\ its first version with fixed levels; re-planned vs.\ writer-only attempts; focus workload vs.\ whole task; and workload groups on vs.\ off.
\item \emph{More problems} beyond the 14 of \S\ref{sec:batch}: the FP8 tasks already in the repository (a different precision class without a dominant convolution) and SOL-ExecBench problems from other categories, each with a model of operations and bytes.
\item \emph{Baselines} on the same problems and budget: eager PyTorch, \code{torch.compile} (max-autotune), and at least one published LLM kernel system. For problem 002, eager PyTorch, \code{torch.compile}, and TensorRT are available so far, but no LLM system.
\item \emph{Out-of-sample checks} of the thresholds of the machine check (fusion exposure and split thresholds) and of the Amdahl rule used in choosing lanes, on runs performed after the thresholds were fixed.
\item \emph{End-to-end runs of the default configuration}, including fusion and split lanes, rounds with three lanes, and the host-overhead block, together with a record of how often lane writers modified only their own code.
\item \emph{Cost}: tokens, GPU-hours, and wall-clock time per round and per accepted gain.
\item \emph{Model sensitivity}: other models and reasoning efforts for the writer and the planner.
\item \emph{Reproducibility}: SOL-ExecBench scores of the final kernels measured again from the released code in fresh processes and on different days, and the winners of \S\ref{sec:batch} timed again beside their parents and the reference.
\item \emph{Closing the outer loop}: the self-improving skill of \S\ref{sec:selfskill}, refined on saved nodes and accepted only through the paired verdicts of the node simulator, and then tested on problems on which it was not refined; later, the system's own prompts and thresholds.
\item \emph{Red-teaming the harness}: an agent instructed to raise its score without making the kernel faster, in order to measure which safeguards of Table~\ref{tab:channels} hold and which channels are missing.
\item \emph{The agent fleet} of \S\ref{sec:fleet}, compared with a single search at the same budget.
\end{enumerate}

\begin{table*}[t]
\caption{The winning kernels. Descriptions are condensed from the notes of the child agents. Order: position in which the kernel was timed. Gen.: generations below its seed. All kernels are written in CUDA C++ except that for 005, which uses Triton. \viol: violates a rule of \S\ref{sec:measurement} (\S\ref{sec:batch}).}
\label{tab:winners}
\footnotesize
\begin{adjustbox}{max width=\textwidth}
\begin{tabular}{@{}lp{0.60\textwidth}lrrl@{}}
\toprule
 & Design & Kernel & Order & Gen. & Robustness\\
\midrule
001 & One launch runs weight-gradient workers and the per-query gradient together. Clusters share data for long sequences, ragged shapes have their own path, outputs are kept in L2. & \texttt{81460aacf181} & 43 & 14 & robust\\
002 & FP16 math with FP16 accumulation inside short blocks, summed in FP32 (1.24$\times$ in one step)\viol. Later: halo tiles, leftover tiles split across the GPU, the final pass merged into the second convolution. & \texttt{7ced891aff6f} & 49 & 15 & robust\\
003 & Warp-specialized matrix multiply with variable tile sizes. Large shapes already run at the hardware peak, so only small shapes gained. & \texttt{4c660d964c94} & 55 & 20 & inconclusive\\
004 & Main loop rewritten around 64$\times$64 warp tiles; a separate scheme for small batches. & \texttt{1e9cd5a38289} & 44 & 11 & robust\\
005 & One persistent Triton kernel runs both projections and the convolution; it copies the reference's BF16 rounding order to pass the accuracy rule. & \texttt{9dd887e41def} & 69 & 18 & robust\\
006 & Bulk-copy ring for large shapes, register-only kernels for small ones. The biggest step (1.18$\times$) raises a device-wide L2 limit\viol. & \texttt{6e79fa455163} & 74 & 20 & robust\\
007 & A different FFT method per length: packed power-of-two, smooth-length Bluestein, a dedicated 32768-point path, a direct transform for very short lengths. & \texttt{20188b3a681e} & 17 & 6 & inconclusive\\
008 & Gather by token replaced atomic scatter once outputs were stored with an L2 ``evict last'' hint. & \texttt{fc337d4bd3ff} & 51 & 15 & robust\\
009 & Cached CUDA graph of four matrix multiplies on two priority streams, with a new main loop and per-tile scheduling. & \texttt{dcfe7608c152} & 54 & 16 & robust\\
010 & Matrix multiply that writes straight into the transposed layout, with a separate kernel for small batches. & \texttt{99e467e693bb} & 79 & 25 & robust\\
011 & Position-by-frequency kernel sliced so that each warp writes whole cache lines, with one variant per size band. & \texttt{73c8dee0446c} & 57 & 23 & robust\\
012 & One input value per thread, outputs stored with an L2 ``evict last'' hint. A fresh start at 276 min independently reached the same speed. & \texttt{c2a091543ecd} & 58 & 12 & robust\\
013 & Persistent bulk-copy ring with outputs kept in L2; the weight gradient is reduced without atomics; a separate plan for few rows. & \texttt{1a142722ef73} & 57 & 16 & robust\\
014 & All loads issued first, hand-written sin/cos and a fixed-point warp sum, launched as a one-node CUDA graph. & \texttt{11b12debb4f7} & 64 & 21 & robust\\
\bottomrule
\end{tabular}
\end{adjustbox}
\end{table*}

\section{Detailed Results for the 14 Problems}
\label{app:batch}

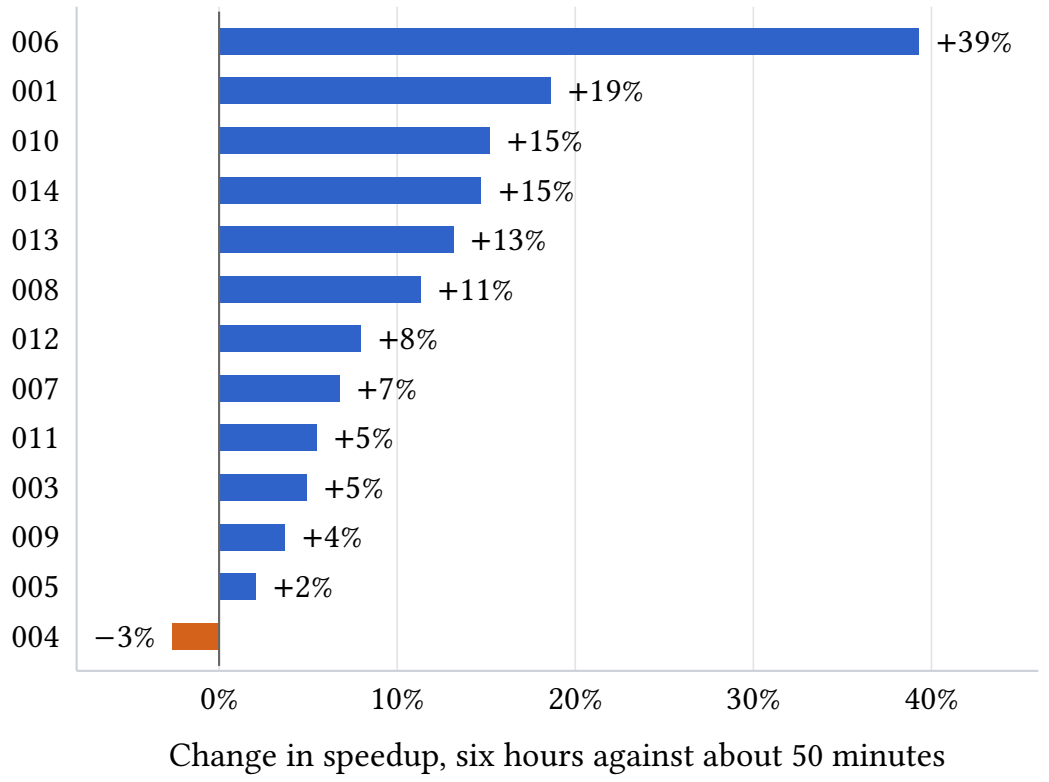
\begin{figure}[!htb]
\centering
\begin{tikzpicture}
\begin{axis}[width=\plotw,height=170pt,xmin=-8,xmax=46,ymin=0.3,ymax=13.7,ytick={1,...,13},yticklabels={004,005,009,003,011,007,012,008,013,014,010,001,006},
 xtick={0,10,20,30,40},xticklabels={0\%,10\%,20\%,30\%,40\%},
 tick label style={font=\figfont},label style={font=\figfont},axis line style={draw=gline},tick style={draw=none},axis x line*=bottom,axis y line*=left,
 xlabel={Change in speedup, six hours against about 50 minutes},
 xmajorgrids,grid style={gline!60,line width=.3pt},clip=false]
\fill[sorange] (axis cs:0,0.73) rectangle (axis cs:-2.63,1.27);
\node[anchor=east,font=\figfont] at (axis cs:-2.63,1) {$-3\%$};
\fill[sblue] (axis cs:0,1.73) rectangle (axis cs:2.07,2.27);
\node[anchor=west,font=\figfont] at (axis cs:2.07,2) {$+2\%$};
\fill[sblue] (axis cs:0,2.73) rectangle (axis cs:3.70,3.27);
\node[anchor=west,font=\figfont] at (axis cs:3.70,3) {$+4\%$};
\fill[sblue] (axis cs:0,3.73) rectangle (axis cs:4.90,4.27);
\node[anchor=west,font=\figfont] at (axis cs:4.90,4) {$+5\%$};
\fill[sblue] (axis cs:0,4.73) rectangle (axis cs:5.46,5.27);
\node[anchor=west,font=\figfont] at (axis cs:5.46,5) {$+5\%$};
\fill[sblue] (axis cs:0,5.73) rectangle (axis cs:6.77,6.27);
\node[anchor=west,font=\figfont] at (axis cs:6.77,6) {$+7\%$};
\fill[sblue] (axis cs:0,6.73) rectangle (axis cs:7.95,7.27);
\node[anchor=west,font=\figfont] at (axis cs:7.95,7) {$+8\%$};
\fill[sblue] (axis cs:0,7.73) rectangle (axis cs:11.31,8.27);
\node[anchor=west,font=\figfont] at (axis cs:11.31,8) {$+11\%$};
\fill[sblue] (axis cs:0,8.73) rectangle (axis cs:13.14,9.27);
\node[anchor=west,font=\figfont] at (axis cs:13.14,9) {$+13\%$};
\fill[sblue] (axis cs:0,9.73) rectangle (axis cs:14.71,10.27);
\node[anchor=west,font=\figfont] at (axis cs:14.71,10) {$+15\%$};
\fill[sblue] (axis cs:0,10.73) rectangle (axis cs:15.18,11.27);
\node[anchor=west,font=\figfont] at (axis cs:15.18,11) {$+15\%$};
\fill[sblue] (axis cs:0,11.73) rectangle (axis cs:18.60,12.27);
\node[anchor=west,font=\figfont] at (axis cs:18.60,12) {$+19\%$};
\fill[sblue] (axis cs:0,12.73) rectangle (axis cs:39.30,13.27);
\node[anchor=west,font=\figfont] at (axis cs:39.30,13) {$+39\%$};
\draw[black!60,line width=.4pt] (axis cs:0,.4) -- (axis cs:0,13.6);
\end{axis}
\end{tikzpicture}
\caption{Change in final speedup relative to an earlier batch that searched each problem for about 50 minutes (13 shared problems). The earlier batch ran at an unpinned clock, so differences of a few percent are not reliable. Problem 004 lost 156 minutes to a usage limit.}
\label{fig:earlier}
\end{figure}

This appendix supplements \S\ref{sec:batch}. The numbers are taken from the interim report of 22 December 2026 on the batch and apply to one RTX 5090 pinned to 2407~MHz core and 13801~MHz memory. Table~\ref{tab:hours} shows the progress of each search, Fig.~\ref{fig:earlier} compares the results with those of the earlier batch, and Table~\ref{tab:winners} describes the winning kernels. All 14 winners passed the checks for memory errors and races. Problem 015 was still being searched and is not included.

\begin{table}[!htb]
\caption{Share of the final speedup (\%) reached after each hour of search. Values are rounded, so an entry of 100 can still be slightly below the final value. Problem 007 ran for 428 minutes.}
\label{tab:hours}
\footnotesize
\begin{tabular}{@{}lrrrrr@{}}
\toprule
Problem & 1 h & 2 h & 3 h & 4 h & 5 h\\
\midrule
001 & 84 & 90 & 97 & 98 & 100\\
002 & 81 & 84 & 89 & 94 & 97\\
003 & 99 & 99 & 99 & 100 & 100\\
004 & 98 & 98 & 98 & 98 & 99\\
005 & 96 & 99 & 100 & 100 & 100\\
006 & 79 & 97 & 98 & 100 & 100\\
007 & 80 & 87 & 89 & 96 & 96\\
008 & 96 & 98 & 100 & 100 & 100\\
009 & 97 & 98 & 98 & 99 & 100\\
010 & 92 & 97 & 98 & 99 & 100\\
011 & 97 & 98 & 99 & 99 & 100\\
012 & 96 & 100 & 100 & 100 & 100\\
013 & 96 & 97 & 99 & 100 & 100\\
014 & 97 & 98 & 99 & 99 & 100\\
\midrule
Geometric mean & 91.7 & 95.6 & 97.2 & 98.7 & 99.4\\
\bottomrule
\end{tabular}
\end{table}

\end{document}